\documentclass[10pt,twocolumn,letterpaper]{article}

\usepackage[pagenumbers]{cvpr} 

\definecolor{cvprblue}{rgb}{0.21,0.49,0.74}
\usepackage[pagebackref,breaklinks,colorlinks,allcolors=cvprblue]{hyperref}
\usepackage{multirow}
\usepackage{graphicx}
\usepackage{subcaption}
\usepackage{xcolor}

\newcommand{\best}[1]{\textbf{#1}}
\newcommand{\second}[1]{\underline{#1}}

\def\confName{CVPR}
\def\confYear{2027}

\title{GazeAhead: Future Gaze Anticipation in Driving Scenes}

\author{
Dionysios Kritharoulas$^{1}$ \quad
Arkady Zgonnikov$^{1}$ \quad
Ville Kyrki$^{2}$ \quad
Farzeen Munir$^{2}$\\[0.5em]
$^{1}$Department of Cognitive Robotics, Delft University of Technology, The Netherlands\\
$^{2}$Department of Electrical Engineering and Automation, Aalto University, Finland
}

\begin{document}
 \maketitle
 \begin{abstract}
Driver gaze models can provide cues about which parts of a driving scene are relevant to the ongoing task by estimating where drivers direct their visual attention. Recent work has made substantial progress in estimating gaze within observed scenes, while anticipating future driver attention from observed video remains comparatively underexplored. Such anticipation could provide driver-assistance systems with an earlier indication of scene regions that may become relevant before the driver attends to them. To address this gap, we propose \textbf{GazeAhead}, a multi-horizon model that predicts future spatial gaze distributions from egocentric video observed only up to the present, without access to future frames, gaze history, or auxiliary driving signals. GazeAhead adapts driving-pretrained predictive video representations and combines temporal self-attention with recurrent latent forecasting to model gaze across successive future horizons within a single network.
Evaluation on BDD-A, TrafficGaze, and DR(eye)VE shows a 9--16\% reduction in KL divergence relative to the strongest baseline, alongside best or tied-best correlation and similarity across anticipation horizons (0.5s to 1.8s). Stratifying test samples by Jensen--Shannon divergence between current and future gaze distributions shows that these improvements persist across gaze-change levels, with larger relative gains in correlation and similarity when gaze changes substantially.
\end{abstract}

\begin{figure*}[t]
    \centering
    \includegraphics[width=17cm]{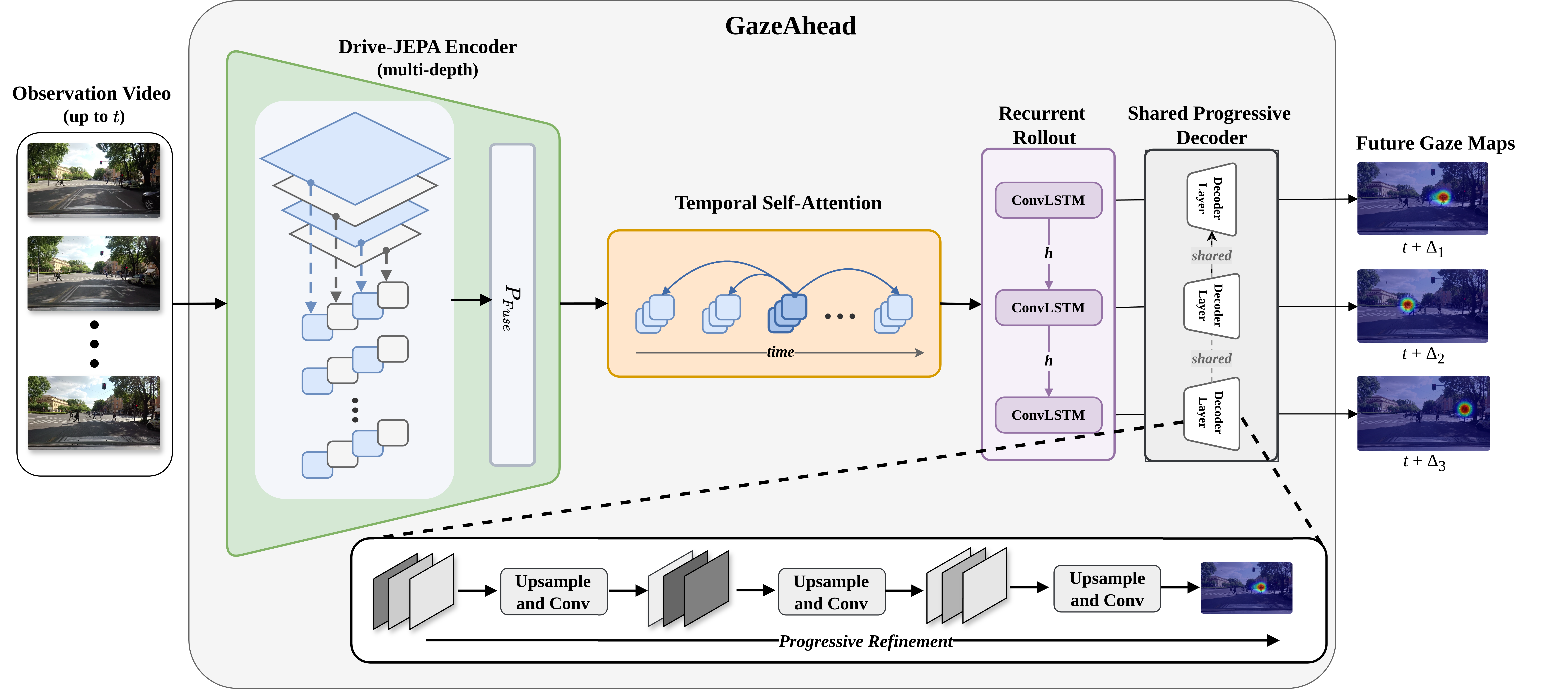}
    \caption{
    Overview of GazeAhead. Given driving video observed up to time \(t\), multi-layer Drive-JEPA features are fused and temporally aggregated through self-attention. The resulting context initializes a recurrent ConvLSTM rollout, and a shared progressive decoder maps future latent states to gaze distributions. Three future horizons are illustrated, although the model supports arbitrary \(K\), with all horizons jointly supervised during training.
    }
    \label{fig:gazeahead_architecture}
\end{figure*}    
 \section{Introduction}
\label{sec:intro}

Identifying task-relevant road users and scene elements is important for autonomous driving systems as it can support more informed decision making~\cite{hazard2022importance,hu2023uniad}. However, detecting them does not by itself indicate which of them matter for the driving task at hand~\cite{ohnbar2017importance,rahimpour2019icare}. Determining their relevance requires reasoning over the driving context, road-user intent, their relationship to the ego vehicle, and interactions among surrounding agents~\cite{li2022important,rahimpour2019icare}. Human drivers perform this prioritization naturally, selectively allocating their attention according to the driving task and surrounding context~\cite{zheng2026humanattention,scout}. Their gaze acts as an observable signal that can reveal which parts of the scene they focus on across different driving situations~\cite{HENDERSON2003498}. Although gaze provides only a partial measure of visual attention, since drivers can also acquire task-relevant information through peripheral vision without directly fixating it~\cite{10.3389/fnrgo.2021.778043}, models of human driver gaze behaviour can nevertheless support attention-aware assistive and perception systems by highlighting regions of the driving scene that may be relevant to the task~\cite{pal2020gaze}.

This motivation has led to a growing body of work on models that predict driver gaze based on driving scene information. Existing methods accurately estimate spatial gaze-maps incorporating temporal context, scene semantics, and driving-specific cues~\cite{mtsf,pal2020gaze,scout,saliencymamba}. 
However, these methods model gaze only for \textit{current} frames (i.e., frames that have already been observed), whereas driver gaze shifts continually as situations evolve, often in response to cues that precede the event itself~\cite{eisma2022attention}. A model that instead anticipates where drivers will look \textit{in the future} could indicate which scene regions are about to become relevant, giving downstream systems time to act on that information rather than merely reflecting the present.

To address these limitations, we propose \textbf{GazeAhead}, a video-only model that anticipates driver gaze distributions at multiple future time steps. GazeAhead builds on predictive video representation learning, which captures temporal dependencies and scene dynamics through masked latent prediction. Its effectiveness for motion understanding and action anticipation was previously demonstrated by V-JEPA 2~\cite{vjepa2}, with related applications to video saliency prediction~\cite{predjsal}. We use the visual encoder pretrained within Drive-JEPA~\cite{wang2026drive} on driving footage, followed by temporal self-attention to integrate observed features. A ConvLSTM recurrently forecasts future latent states, which a shared progressive spatial decoder maps to gaze distributions. We evaluate GazeAhead across multiple anticipation horizons on three driver gaze  datasets: BDD-A~\cite{bdda}, TrafficGaze~\cite{trafficgaze}, and DR(eye)VE~\cite{dreyeve}. Because existing approaches to future driver gaze modeling use different input assumptions and prediction objectives, they do not directly match our video-only spatial anticipation setting. We therefore compare GazeAhead against current-frame gaze models adapted to the future gaze anticipation setting, as well as gaze-anticipation methods originally developed for egocentric videos of human everyday activities. Beyond aggregate results, we analyze the performance of GazeAhead as a function of the Jensen--Shannon (JS) divergence~\cite{lin1991divergence} between current and future gaze distributions, examining how different methods behave as the change between the current and future gaze distributions increases. Our key contributions are:
\begin{itemize}
    \item GazeAhead -- a video-only framework for egocentric driver gaze anticipation that adapts driving-pretrained V-JEPA encoder and combines temporal attention with recurrent latent forecasting to model gaze distributions over multiple future time steps within a single model.

    \item A systematic evaluation across three driving-attention datasets and multiple anticipation horizons, including an analysis of how performance varies with the degree of current-to-future gaze-distribution change.
\end{itemize}

\section{Related work}
\label{sec:related_work}

\subsection{Driver Gaze Estimation}

Driver gaze prediction estimates visual attention from egocentric road scenes. Early methods adapted image saliency models to frame-level fixation prediction~\cite{deng2016does,tawari2017computational}. Subsequent work incorporated driving-specific semantics to identify task-relevant objects~\cite{pal2020looking,xia2018predicting}, temporal modeling to capture scene dynamics~\cite{palazzi2018predicting,fang2021dada}, and explicit task conditioning~\cite{kotseruba2024understanding,kotseruba2024scout+}. Representative approaches include MTSF~\cite{mtsf}, which fuses multi-scale spatiotemporal features; SalM$^2$~\cite{saliencymamba}, which combines semantic guidance with efficient Mamba-based prediction; and SCOUT/SCOUT+~\cite{kotseruba2024understanding,kotseruba2024scout+}, which condition attention on maneuvers and road context. These methods primarily estimate gaze within the already observed scenes (\emph{current-frame} prediction).Related work uses human gaze information to anticipate accidents~\cite{fang2021dada}, but forecasts accident occurrence rather than where drivers will look next. Thus, existing driver-attention methods do not directly address forecasting gaze distributions at unobserved future times. We study this task using only driving video available up to the present.


\subsection{Egocentric Gaze Anticipation}
Egocentric gaze anticipation predicts \emph{future} gaze from first-person video observed up to the present. It differs from gaze \emph{estimation}~\cite{li2018eye,lai2024eye}, which predicts attention within the already observed frames. Deep Future Gaze~\cite{zhang2017deep} anticipates gaze by generating future frames and predicting fixations on the synthesized content. Multimodal approaches additionally exploit activity-related cues: CSTS~\cite{csts} combines audio and video through contrastive spatial--temporal separable fusion. Recent work extends anticipation to three dimensions. EgoSpanLift~\cite{yun2026gaze} forecasts future visual attention regions in a 3D scene, while Ryan et al.~\cite{ryan2026forecasting} predict sequences of future 3D fixations from video, head pose and past gaze. These approaches provide relevant comparisons, but their transfer to driving requires evaluation. Urban driving involves distant targets, multiple moving road users and vehicle ego-motion, differing from the close-range interactions common in everyday egocentric activities. We study video-only driver gaze anticipation across forecasting horizons.

\subsection{Predictive Video Representation Learning}

Self-supervised video learning captures spatiotemporal structure through contrastive learning~\cite{qian2021spatiotemporal}, future-feature prediction~\cite{han2020memory,han2019video}, or masked pixel reconstruction~\cite{tong2022videomae}. Joint-embedding predictive architectures instead predict learned representations~\cite{assran2023self}. V-JEPA extends this principle to masked spatiotemporal features~\cite{bardes2024revisiting}; V-JEPA~2 demonstrates transfer to action anticipation~\cite{assran2025v}, while V-JEPA~2.1 improves spatial and temporal grounding through dense predictive supervision~\cite{mur2026v}. Drive-JEPA adapts predictive pretraining to driving video and combines its encoder with multimodal trajectory distillation for planning~\cite{wang2026drive}. We investigate whether these driving-adapted representations support gaze anticipation, using future gaze supervision without explicitly generating future frames or scene features.

\section{Method}
\label{sec:method}

\subsection{Problem Formulation}
\label{sec:problem_formulation}

Given an observed egocentric driving clip \(X_t=\{I_{t-T_o+1},\ldots,I_t\}\), where \(I_t\) denotes the frame at time \(t\) and \(T_o\) is the number of observed frames, we predict gaze distributions at \(K\) future offsets \(0<\delta_1<\cdots<\delta_K\) as \(f_\theta(X_t)=\{\hat G_{t+\delta_k}\}_{k=1}^{K}\). Each target \(G_{t+\delta_k}\in\mathbb{R}_{+}^{H\times W}\) is a normalized spatial gaze distribution over the image plane. The model uses only frames observed up to \(t\); future frames are excluded, and future ground-truth gaze maps serve solely as training targets. Fig.~\ref{fig:gazeahead_architecture} illustrates GazeAhead, which fuses multi-layer Drive-JEPA features, integrates temporal context through self-attention, and forecasts future latent states using a ConvLSTM. A shared progressive decoder maps these states to gaze distributions. Each module is discuss below. 



\subsection{Multi-Layer Spatiotemporal Feature Extraction}
\label{sec:video_encoder}

We encode the observed driving clip using the visual encoder pretrained within Drive-JEPA~\cite{wang2026drive}. Rather than relying only on the final encoder layer, we retain features from a set of $(m)$ selected layers,indexed by $\mathcal{S}=\{{\ell_1,\ldots,\ell_m}\}$. The each layer $\ell \in \mathcal{S}$ is arranged as a spatiotemporal 
\begin{equation}
    F^{(\ell_m)}
\in
\mathbb{R}^{T_p\times d_e\times H_p\times W_p},
\end{equation}
where $(T_p)$ is the number of temporal token positions, $(d_e)$ is the feature dimension, and $(H_p\times W_p)$ is the spatial token-grid resolution. These tensors share the same grid, enabling fusion across layers at corresponding spatial and temporal positions. To adapt the driving-pretrained encoder to gaze anticipation, the original Drive-JEPA parameters are kept frozen and Low-Rank Adaptation (LoRA)~\cite{hu2022lora} is introduced into the joint query-key-value projections of the attention blocks.



At each temporal position \(\tau\), we concatenate the selected encoder layer along the features dimension and fuse them 
\begin{equation}
F_{\tau}^{\mathrm{multi}}
=
\operatorname{Concat}
\left(
F_{\tau}^{(\ell_1)},
\ldots,
F_{\tau}^{(\ell_m)}
\right),
\end{equation}
then projecting to a common feature dimension \(d\),
\begin{equation}  
\tilde F_\tau
=
P_{\mathrm{fuse}}
\left(
F_{\tau}^{\mathrm{multi}}
\right),
\qquad
\tilde F_\tau
\in
\mathbb{R}^{d\times H_p\times W_p},
\end{equation}
where \(P_{\mathrm{fuse}}\) denotes a \(1\times1\) convolution followed by normalization and activation. The fused feature maps
$
\left\{
\tilde F_1,\ldots,\tilde F_{T_p}
\right\}
$ form the spatiotemporal feature sequence used for temporal aggregation.

\subsection{Temporal Feature Aggregation}
\label{sec:temporal_context}


Although Drive-JEPA already encodes temporal information, we further aggregate the observed sequence using temporal self-attention while preserving the spatial organization of the feature maps. For each spatial location \((i,j)\), the corresponding features across the \(T_p\) temporal positions form the sequence
\begin{equation}
U_{i,j}
=
\left[
\tilde F_1(:,i,j),
\ldots,
\tilde F_{T_p}(:,i,j)
\right]
\in
\mathbb{R}^{T_p\times d}.
\end{equation}

Learned temporal positional embeddings are added to preserve temporal ordering. The resulting sequence is then processed by \(L_T\) transformer blocks, with self-attention applied only along the temporal dimension for each fixed spatial location. Let \(U_{i,j}^{(L_T)}\) denote the output of the final temporal transformer block. We retain the contextualized feature corresponding to the latest observed temporal position,
\begin{equation}
A_t(i,j)
=
U_{i,j}^{(L_T)}[T_p],
\end{equation}
yielding the aggregated observed context
$
A_t
\in
\mathbb{R}^{d\times H_p\times W_p}.$ The representation \(A_t\) summarizes the observed driving sequence and is used as input to the recurrent future gaze forecasting module.

\subsection{Recurrent Future Gaze Forecasting}
\label{sec:future_rollout}

To anticipate how driver attention evolves beyond the observation window, we propagate the aggregated observed context \(A_t\) through a recurrent latent rollout using a convolutional LSTM (ConvLSTM). Each recurrent step corresponds to one future anticipation horizon. We denote the evolving future latent representation at rollout step \(k\) by \(Z_k\) and initialize it as,
$
Z_0=A_t.
$ The ConvLSTM hidden and cell states, denoted by \(h_k\) and \(c_k\), are initialized as \(h_0=c_0=0\). Starting from the observed context \(Z_0=A_t\), the latent representation is evolved recursively as
\begin{equation}
\begin{aligned}
(h_k,c_k)
&=
\operatorname{ConvLSTM}
\left(
Z_{k-1},
h_{k-1},
c_{k-1}
\right), \\
R_k
&=
N(h_k), \\
Z_k
&=
Z_{k-1}
+
\alpha_k R_k,
\qquad k=1,\ldots,K,
\end{aligned}
\end{equation}
where \(N\) is a shared \(3\times3\) convolution that maps the ConvLSTM hidden state to a latent residual update \(R_k\), and \(\alpha_k\in(0,1)\) is a learned scalar gate, implemented with a sigmoid, that controls the magnitude of the update at each rollout step. Each evolved latent representation \(Z_k\) is mapped to its corresponding future gaze distribution using a shared decoder \(D\),
\begin{equation}  
\hat{G}_{t+\delta_k}
=
D(Z_k),
\qquad
k=1,\ldots,K.
\end{equation}

The decoder progressively restores the spatial resolution through upsampling and convolutional refinement stages. The same decoder is applied at every rollout step, so predictions at different anticipation horizons arise from the evolving latent representations \(Z_k\) rather than from separate horizon-specific prediction heads. The complete recurrent rollout therefore produces
$
\left\{
\hat{G}_{t+\delta_1},
\ldots,
\hat{G}_{t+\delta_K}
\right\}
$ from a single observed video sequence.





 \section{Experimental Setup}
\label{sec:setup}

\begin{table}[t]
\centering
\caption{Temporal input configuration for each method. Input duration denotes
the time covered by the observed frames up to time \(t\). $\Delta$ denotes the anticipation horizon.}
\label{tab:input_context}
\scriptsize
\setlength{\tabcolsep}{3pt}
\begin{tabular}{@{}lccc@{}}
\toprule
& &
\multicolumn{2}{c}{\textbf{Input duration}} \\
\cmidrule(l){3-4}
\textbf{Method} &
\textbf{Frames} &
\shortstack{\textbf{BDD-A / TrafficGaze}\\
\(\Delta=\{0.5,1.0,1.5\}\) s} &
\shortstack{\textbf{DR(eye)VE}\\
\(\Delta=\{0.6,1.2,1.8\}\) s} \\
\midrule
GazeAhead        & 8  & \(0.5\) s & \(4.2\) s \\
SCOUT            & 16 & \(0.5\) s & \(9.0\) s \\
MTSF             & 16 & \(0.5\) s & \(9.0\) s \\
SalM$^2$         & 1  & single frame & single frame \\
CSTS             & 8  & \(0.5\) s & n/a \\
Deep Future Gaze & 1  & single frame & single frame \\
\bottomrule
\end{tabular}
\end{table}

\paragraph{Datasets}
\label{sec:datasets}

We evaluated GazeAhead on three established driver gaze datasets: BDD-A~\cite{bdda}, TrafficGaze (TDV)~\cite{trafficgaze}, and DR(eye)VE~\cite{dreyeve}. BDD-A contains 1,232 approximately 10-s driving clips, totaling about 3.5 hours, selected around braking events in busy urban environments. TrafficGaze contains 16 urban-road driving videos ranging from 52 to 181 s in duration, totaling approximately 43 minutes. DR(eye)VE contains 74 five-minute real-world driving videos, totaling approximately 6 hours, recorded across downtown, countryside, and highway environments. We follow the standard train-test splits used in prior work. BDD-A and TrafficGaze are processed at 30 fps and evaluated at anticipation horizons of \(\Delta\in{0.5,1.0,1.5}\) s, while DR(eye)VE is temporally subsampled to approximately (0.6) s between consecutive frames and evaluated at \(\Delta\in{0.6,1.2,1.8}\) s.


\paragraph{Baselines}
We compare GazeAhead against two groups of baselines. First, we consider driver gaze estimation methods designed to predict attention in the currently observed scene: SCOUT~\cite{scout}, MTSF~\cite{mtsf}, and SalM$^2$~\cite{saliencymamba}. We adapt these methods to gaze anticipation by shifting their supervision to the future gaze distribution at \(t+\Delta\) while retaining their original architectures. Since these methods do not natively model a future gaze sequence, a separate model instance is trained for each anticipation horizon. Second, we evaluate Deep Future Gaze (DFG)~\cite{deepfuturegaze} and CSTS~\cite{csts}, which were originally developed for gaze anticipation in egocentric videos of everyday activities and natively generate gaze predictions over multiple future time steps. Their multi-horizon formulation is therefore retained in our setup. For CSTS and SCOUT, which originally receive additiona inputs, we use their vision-only variants in order to be compatible with our video-only setup.

\begin{table*}[t]
\centering
\caption{Quantitative comparison on BDD-A and DR(eye)VE across anticipation horizons. Best and second-best results are shown in bold and underlined, respectively. \textit{n/a} denotes methods not evaluated on the corresponding dataset.}
\label{tab:bdda_dreyeve_results}
\scriptsize
\setlength{\tabcolsep}{1.8pt}
\begin{tabular}{lcccccccccccccccccc}
\toprule
& \multicolumn{9}{c}{\textbf{BDD-A}}
& \multicolumn{9}{c}{\textbf{DR(eye)VE}} \\
\cmidrule(lr){2-10}
\cmidrule(lr){11-19}

& \multicolumn{3}{c}{\textbf{0.5 s}}
& \multicolumn{3}{c}{\textbf{1.0 s}}
& \multicolumn{3}{c}{\textbf{1.5 s}}
& \multicolumn{3}{c}{\textbf{0.6 s}}
& \multicolumn{3}{c}{\textbf{1.2 s}}
& \multicolumn{3}{c}{\textbf{1.8 s}} \\
\cmidrule(lr){2-4}
\cmidrule(lr){5-7}
\cmidrule(lr){8-10}
\cmidrule(lr){11-13}
\cmidrule(lr){14-16}
\cmidrule(lr){17-19}

\textbf{Method}
& KLD $\downarrow$ & CC $\uparrow$ & SIM $\uparrow$
& KLD $\downarrow$ & CC $\uparrow$ & SIM $\uparrow$
& KLD $\downarrow$ & CC $\uparrow$ & SIM $\uparrow$
& KLD $\downarrow$ & CC $\uparrow$ & SIM $\uparrow$
& KLD $\downarrow$ & CC $\uparrow$ & SIM $\uparrow$
& KLD $\downarrow$ & CC $\uparrow$ & SIM $\uparrow$ \\
\midrule

SCOUT (vision-only)
& 1.17 & 0.62 & 0.48
& 1.24 & 0.59 & 0.44
& 1.28 & 0.57 & 0.42
& 1.46 & 0.56 & 0.41
& 1.49 & 0.55 & 0.39
& \second{1.47} & \second{0.56} & \second{0.41} \\

MTSF
& 1.16 & \second{0.64} & 0.43
& 1.25 & 0.61 & 0.44
& 1.33 & \second{0.60} & 0.39
& 1.54 & \second{0.57} & \second{0.42}
& 1.56 & 0.55 & \second{0.40}
& 1.67 & 0.53 & 0.37 \\

SalM$^2$
& 1.16 & 0.62 & 0.45
& 1.22 & 0.60 & 0.44
& \second{1.22} & \second{0.60} & 0.43
& \second{1.42} & \second{0.57} & 0.40
& \second{1.46} & \second{0.56} & 0.39
& 1.50 & \second{0.56} & 0.39 \\

Deep Future Gaze
& 1.52 & 0.50 & 0.38
& 2.13 & 0.42 & 0.27
& \textit{n/a} & \textit{n/a} & \textit{n/a}
& 1.55 & 0.55 & 0.37
& 1.70 & 0.52 & 0.38
& 1.55 & 0.54 & 0.36 \\

CSTS (vision-only)
& \second{1.13} & \second{0.64} & \second{0.50}
& \second{1.19} & \second{0.62} & \second{0.49}
& 1.23 & \second{0.60} & \second{0.47}
& \textit{n/a} & \textit{n/a} & \textit{n/a}
& \textit{n/a} & \textit{n/a} & \textit{n/a}
& \textit{n/a} & \textit{n/a} & \textit{n/a} \\

\midrule

\textbf{GazeAhead (Ours)}
& \best{0.95} & \best{0.68} & \best{0.52}
& \best{1.02} & \best{0.66} & \best{0.50}
& \best{1.09} & \best{0.63} & \best{0.48}
& \best{1.22} & \best{0.62} & \best{0.47}
& \best{1.28} & \best{0.60} & \best{0.46}
& \best{1.34} & \best{0.59} & \best{0.44} \\

\bottomrule
\end{tabular}
\end{table*}

\begin{table*}[t]
\centering
\caption{Quantitative comparison on TrafficGaze across anticipation horizons. Best and second-best results are shown in bold and underlined, respectively.}
\label{tab:trafficgaze_results}
\scriptsize
\setlength{\tabcolsep}{2.2pt}
\begin{tabular}{lcccccccccccccccccc}
\toprule
& \multicolumn{6}{c}{\textbf{0.5 s}}
& \multicolumn{6}{c}{\textbf{1.0 s}}
& \multicolumn{6}{c}{\textbf{1.5 s}} \\
\cmidrule(lr){2-7}
\cmidrule(lr){8-13}
\cmidrule(lr){14-19}

\textbf{Method}
& KLD $\downarrow$ & CC $\uparrow$ & SIM $\uparrow$ & NSS $\uparrow$ & AUC-J $\uparrow$ & AUC-B $\uparrow$
& KLD $\downarrow$ & CC $\uparrow$ & SIM $\uparrow$ & NSS $\uparrow$ & AUC-J $\uparrow$ & AUC-B $\uparrow$
& KLD $\downarrow$ & CC $\uparrow$ & SIM $\uparrow$ & NSS $\uparrow$ & AUC-J $\uparrow$ & AUC-B $\uparrow$ \\
\midrule

SCOUT (vision-only)
& 0.30 & 0.94 & \second{0.78} & \second{6.01} & \second{0.97} & 0.91
& 0.33 & 0.93 & 0.76 & \best{6.02} & \second{0.97} & 0.90
& 0.34 & 0.92 & 0.75 & 5.86 & \second{0.97} & \second{0.90} \\

MTSF
& 0.32 & 0.94 & 0.77 & 5.77 & \second{0.97} & 0.91
& 0.38 & 0.93 & 0.73 & 5.44 & \second{0.97} & 0.91
& 0.37 & 0.93 & 0.75 & 5.91 & \second{0.97} & \second{0.90} \\

SalM$^2$
& 0.36 & 0.91 & 0.73 & 5.68 & \second{0.97} & 0.91
& 0.40 & 0.90 & 0.71 & 5.37 & \second{0.97} & 0.91
& 0.40 & 0.90 & 0.71 & 5.38 & \second{0.97} & \second{0.90} \\

Deep Future Gaze
& 0.56 & 0.88 & 0.70 & 5.49 & 0.96 & 0.89
& 0.71 & 0.84 & 0.68 & 5.30 & 0.95 & 0.88
& \textit{n/a} & \textit{n/a} & \textit{n/a} & \textit{n/a} & \textit{n/a} & \textit{n/a} \\

CSTS (vision-only)
& \second{0.26} & \second{0.95} & \best{0.80}  & \best{6.02} & \best{0.98} & \second{0.92}
& \second{0.28} & \second{0.95} & \second{0.78}  & \second{6.00} & \second{0.97} & \second{0.92}
& \second{0.30} & \second{0.94} & \second{0.78} & \best{5.95} & \second{0.97} & \second{0.90} \\

\midrule

\textbf{GazeAhead (Ours)}
& \best{0.22} & \best{0.96} & \best{0.80} & \best{6.02} & \best{0.98} & \best{0.93}
& \best{0.24} & \best{0.96} & \best{0.80} & 5.98 & \best{0.98} & \best{0.93}
& \best{0.26} & \best{0.95} &  \best{0.79} & \second{5.94} & \best{0.98} & \best{0.93} \\

\bottomrule
\end{tabular}
\end{table*}

\paragraph{Anticipation protocol}
For BDD-A and TrafficGaze dataset, we sample the input clips for MTSF, SCOUT, and CSTS over the same \(0.5\)-s observation window ending at \(t\), retaining each model’s required number of frames. The single-frame models, SalM\(^2\) and DeepFutureGaze, receive only the frame at \(t\). For DR(eye)VE, consecutive frames in the subsampled sequence are already approximately \(0.6\) s apart, so we apply no further temporal sampling. GazeAhead, SCOUT, and MTSF use consecutive available frames with their required input lengths, resulting in model-specific observation durations. All input sequences end at \(t\), with no access to future frames. Table~\ref{tab:input_context} summarizes the input configurations for all evaluated methods.


\paragraph{Implementation details}
We train GazeAhead using AdamW with an initial learning rate of \(10^{-4}\), weight decay \(10^{-4}\), and batch size 8. Training is performed for up to 30 epochs with early stopping. Model selection is based on validation performance averaged across the predicted anticipation horizons. The Drive-JEPA encoder is adapted using LoRA~\cite{hu2022lora} with rank \(r=8\), scaling factor \(\alpha=16\), and dropout 0.05. Additional optimization and baseline-specific implementation details are provided in the supplementary material. We optimize gaze predictions across all \(K\) anticipation horizons using KL divergence and a correlation loss:
\begin{equation}
\mathcal{L}
=\frac{1}{K}\sum_{k=1}^{K}
\left[
\mathcal{L}_{\mathrm{KL}}\!\left(\hat G_{t+\delta_k},G_{t+\delta_k}\right)
+1-\mathrm{CC}\!\left(\hat G_{t+\delta_k},G_{t+\delta_k}\right)
\right],
\end{equation}
where \(G\) and \(\hat G\) denote ground-truth and predicted gaze distributions, respectively, and \(\mathrm{CC}\) is the Pearson correlation coefficient.

\paragraph{Evaluation metrics}
Following established evaluation practice in driver-attention estimation~\cite{scout,saliencymamba}, we report Kullback--Leibler divergence (KLD), correlation coefficient (CC), and similarity (SIM) on BDD-A and DR(eye)VE. TrafficGaze provides raw fixation points along with the gazemaps, so for this dataset we additionally report normalized scanpath saliency (NSS), AUC-Judd (AUC-J), and AUC-Borji (AUC-B). For consistent comparison across architectures, all predicted gaze maps are bilinearly resized to a single resolution for each dataset before metric computation: \(768\times1024\) for BDD-A, \(720\times1280\) for TrafficGaze, and \(1080\times1920\) for DR(eye)VE.

\section{Experimental Results}
\label{sec:quantitative_results}

\paragraph{Performance}
Tables~\ref{tab:bdda_dreyeve_results} and~\ref{tab:trafficgaze_results} report the quantitative comparison across datasets and anticipation horizons. Across the three datasets, GazeAhead achieves the lowest KLD and the highest or tied-highest CC and SIM at every evaluated anticipation horizon. GazeAhead consistently improves over CSTS -- the strongest competing method on BDD-A and TrafficGaze -- reducing KLD by \(11.4\%{-}15.9\%\) on BDD-A and \(13.3\%{-}15.4\%\) on TrafficGaze, while achieving higher or tied CC and SIM at every horizon. When compared to the driving gaze estimation baselines adapted to gaze anticipation, the gains of GazeAhead are even larger. Relative to the strongest of SCOUT, MTSF, and SalM$^2$ at each horizon, GazeAhead reduces KLD by \(10.7\%{-}18.1\%\) on BDD-A, \(8.8\%{-}14.1\%\) on DR(eye)VE, and \(23.5\%{-}27.3\%\) on TrafficGaze. Moreover, GazeAhead jointly predicts all evaluated future horizons with a single model, whereas these baselines are optimized separately for each target horizon.
On TrafficGaze, which provides raw fixation points, GazeAhead achieves the highest or tied-highest AUC-J and AUC-B at all horizons, with NSS competitive with the best baseline. Its most consistent gains occur in KLD, CC, and SIM across datasets and horizons. These distribution-based metrics assess spatial agreement over scene regions, including object boundaries, rather than only discrete fixation locations~\cite{pal2020looking}. For driving gaze anticipation, recovering this spatial distribution may therefore be more informative for downstream scene understanding and risk assessment than small differences in fixation-level accuracy. The decline of performance with anticipation horizon is similar for all methods (see the supplementary material for detailed plots).

Figure~\ref{fig:qualitative} illustrates that GazeAhead captures the separated attention regions in two urban examples, whereas the baselines concentrate predictions more centrally. In the highway example, we capture both the dominant lower region and the secondary upper region visible in the future ground truth. Across all examples, the predictions of GazeAhead remain more concentrated than the ground-truth distributions; however, this is the case for all tested models. 

\begin{figure*}[t]
    \centering
    \setlength{\tabcolsep}{1pt}
    \begin{tabular}{@{}ccccccc@{}}

    \textbf{Current GT} &
    \textbf{Future GT} &
    \textbf{GazeAhead (ours)} &
    \textbf{CSTS} &
    \textbf{SCOUT} &
    \textbf{MTSF} &
    \textbf{SalM$^2$}  \\[2pt]

    \includegraphics[width=0.138\textwidth]{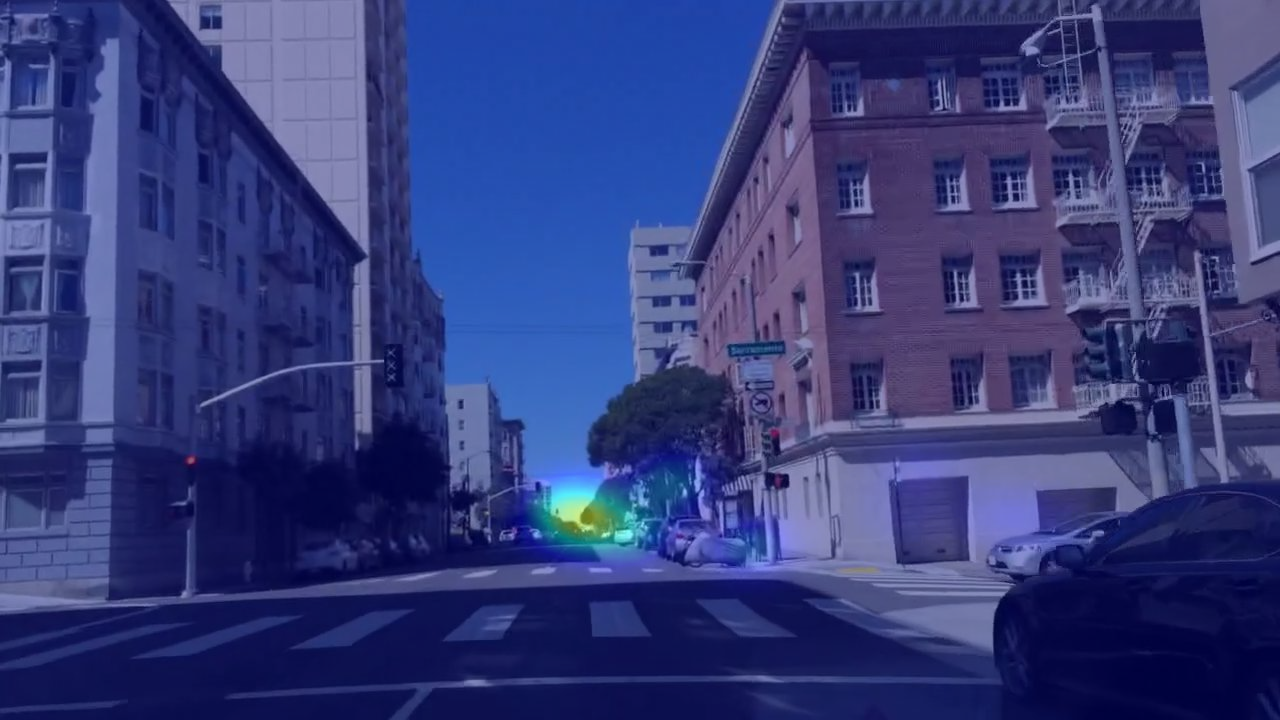} &
    \includegraphics[width=0.138\textwidth]{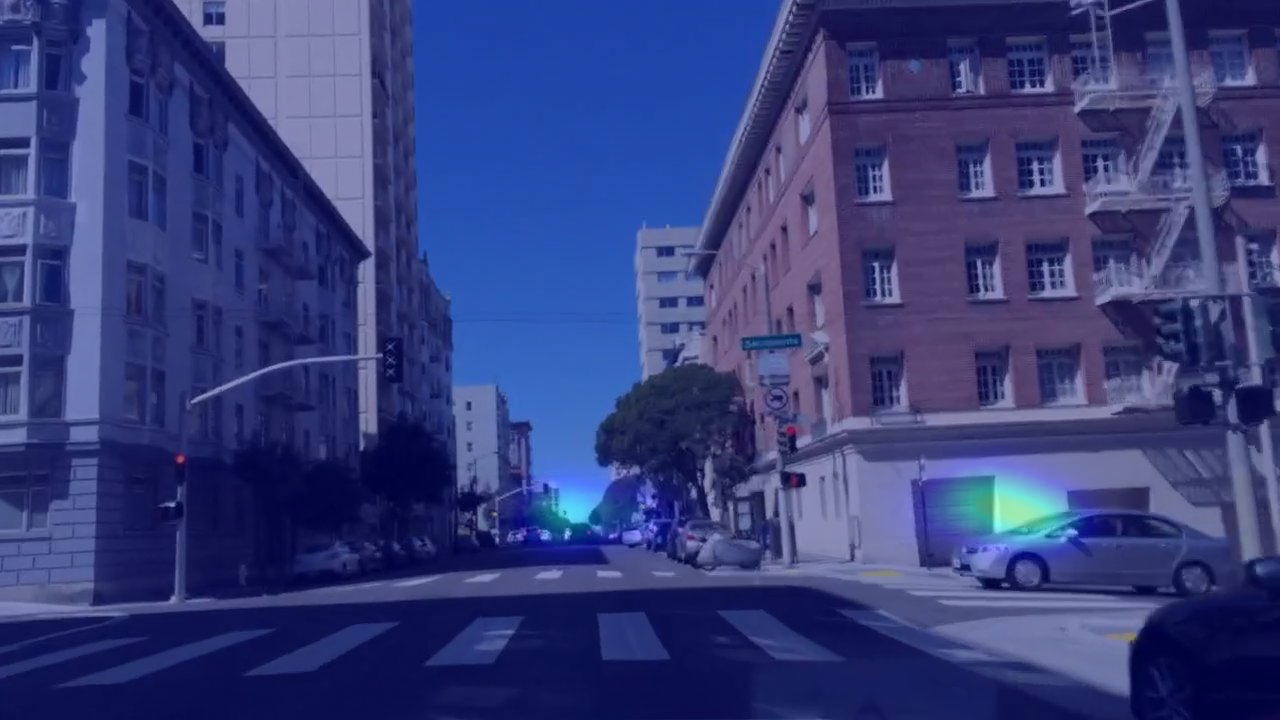} &
    \includegraphics[width=0.138\textwidth]{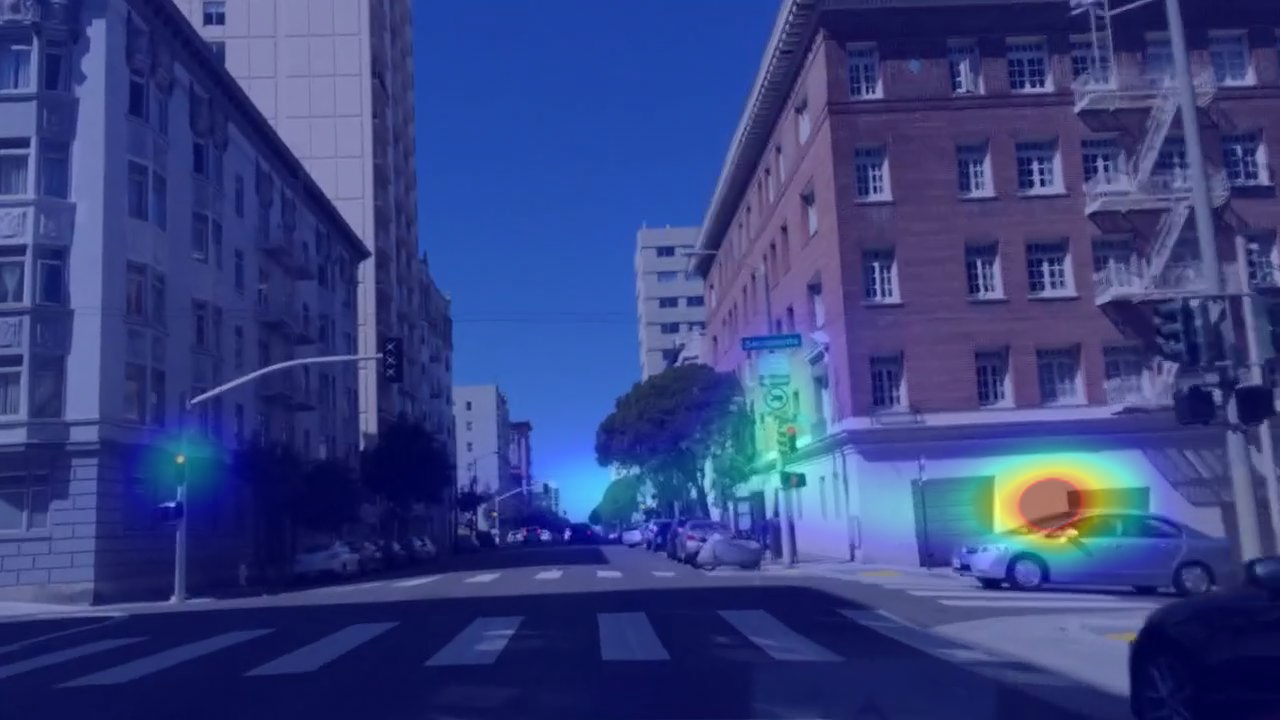} &
    \includegraphics[width=0.138\textwidth]{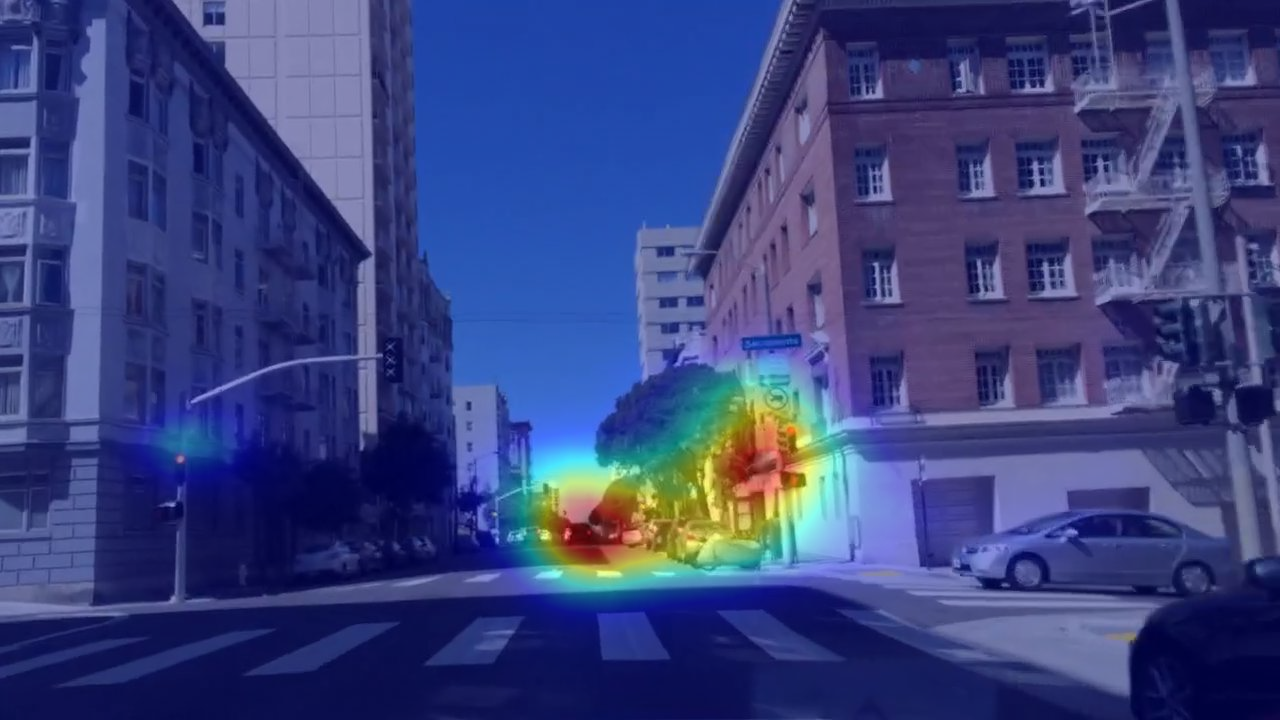} &
    \includegraphics[width=0.138\textwidth]{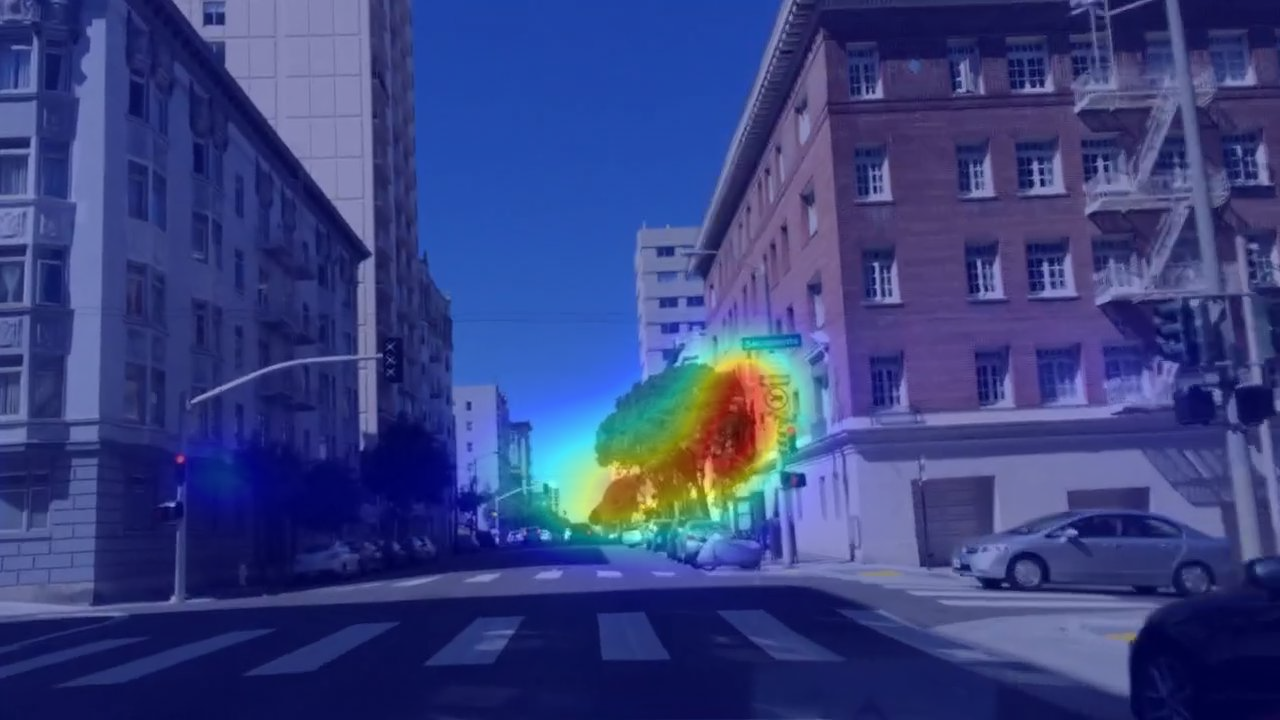} &
    \includegraphics[width=0.138\textwidth]{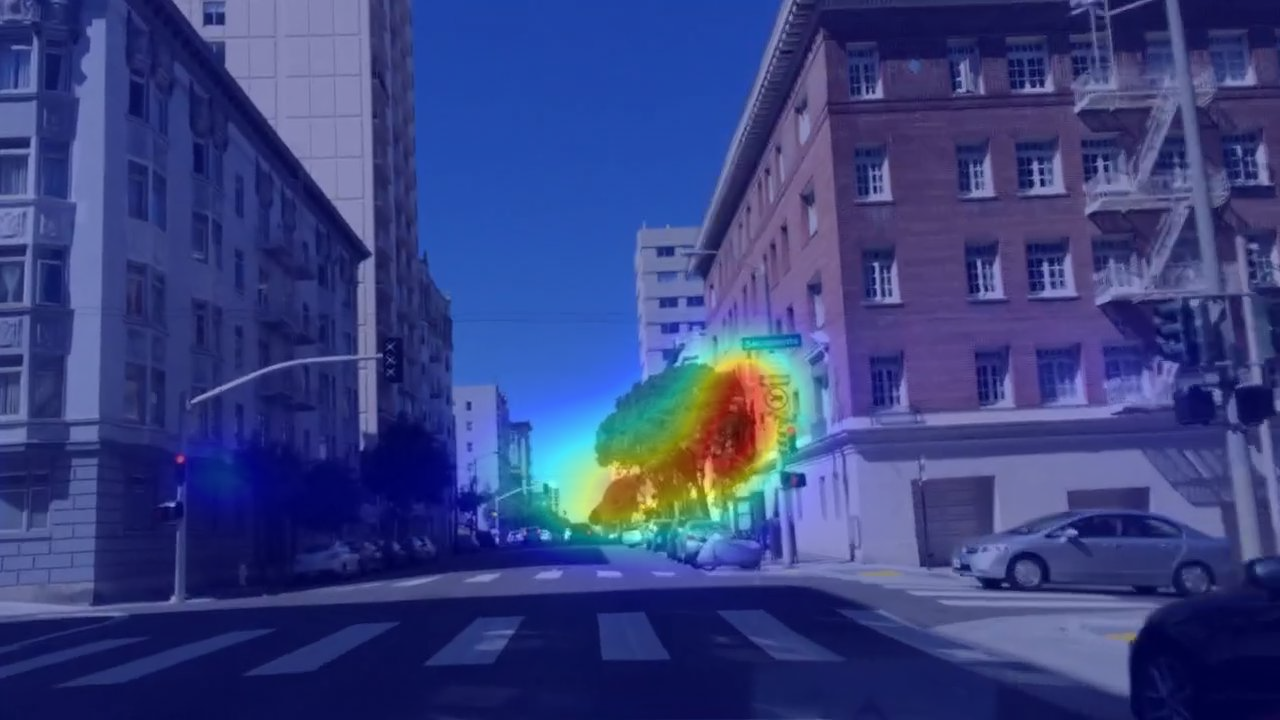} &
    \includegraphics[width=0.138\textwidth]{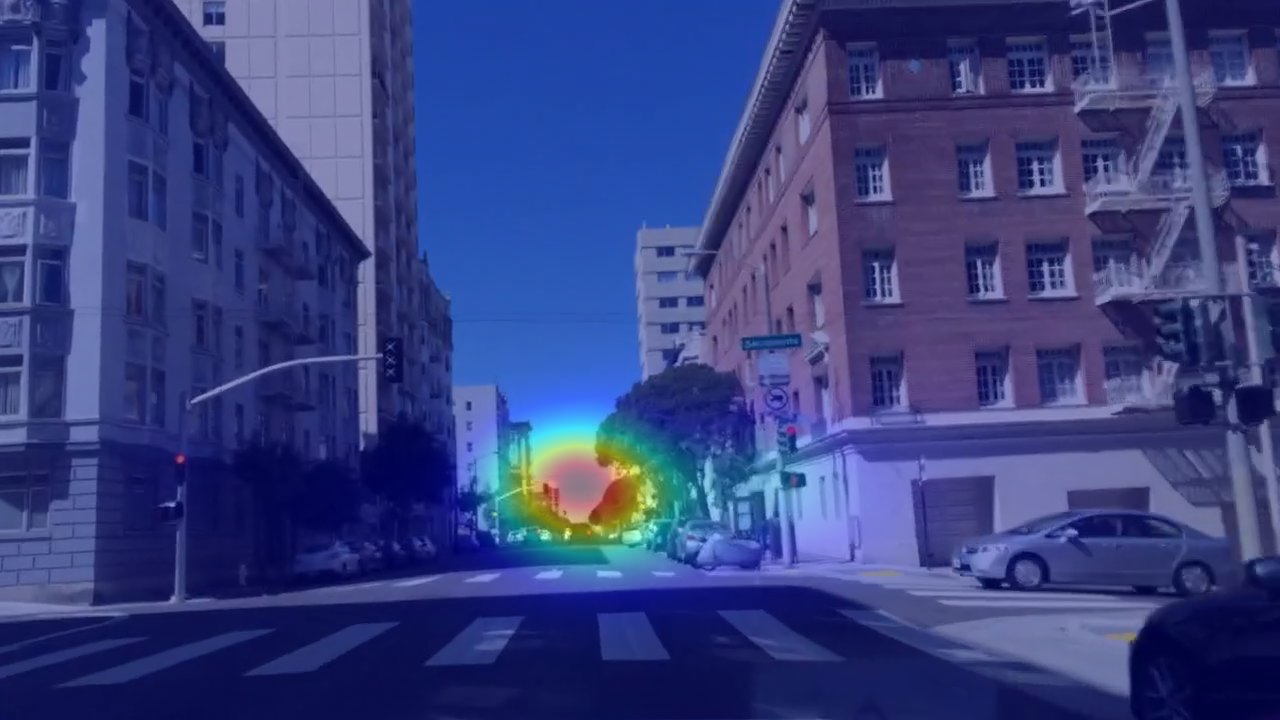}
    \\[2pt]
    
    \includegraphics[width=0.138\textwidth]{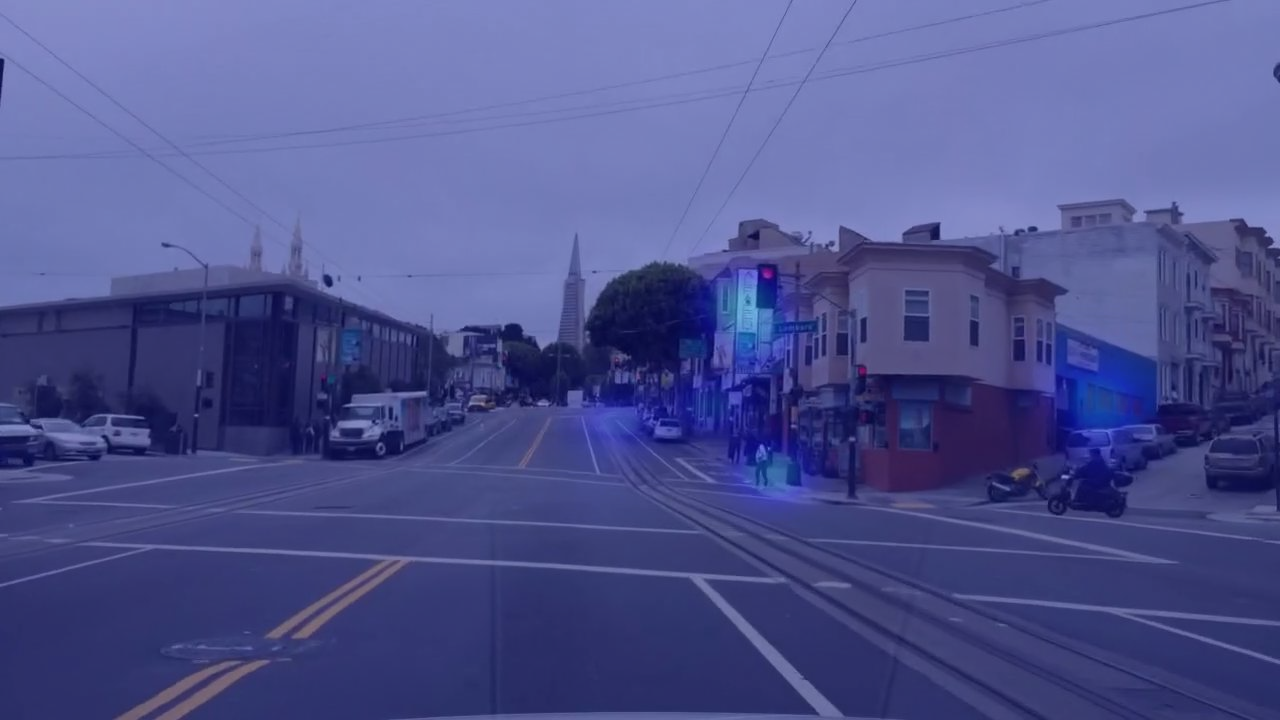} &
    \includegraphics[width=0.138\textwidth]{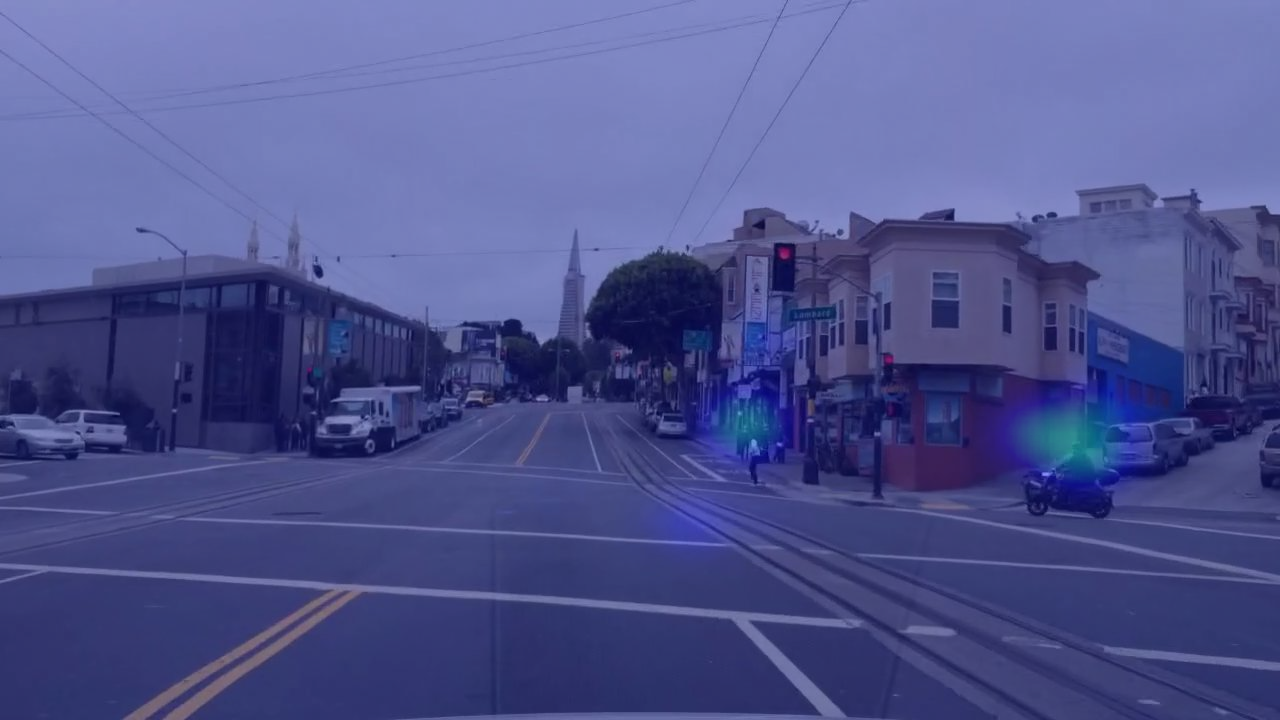} &
    \includegraphics[width=0.138\textwidth]{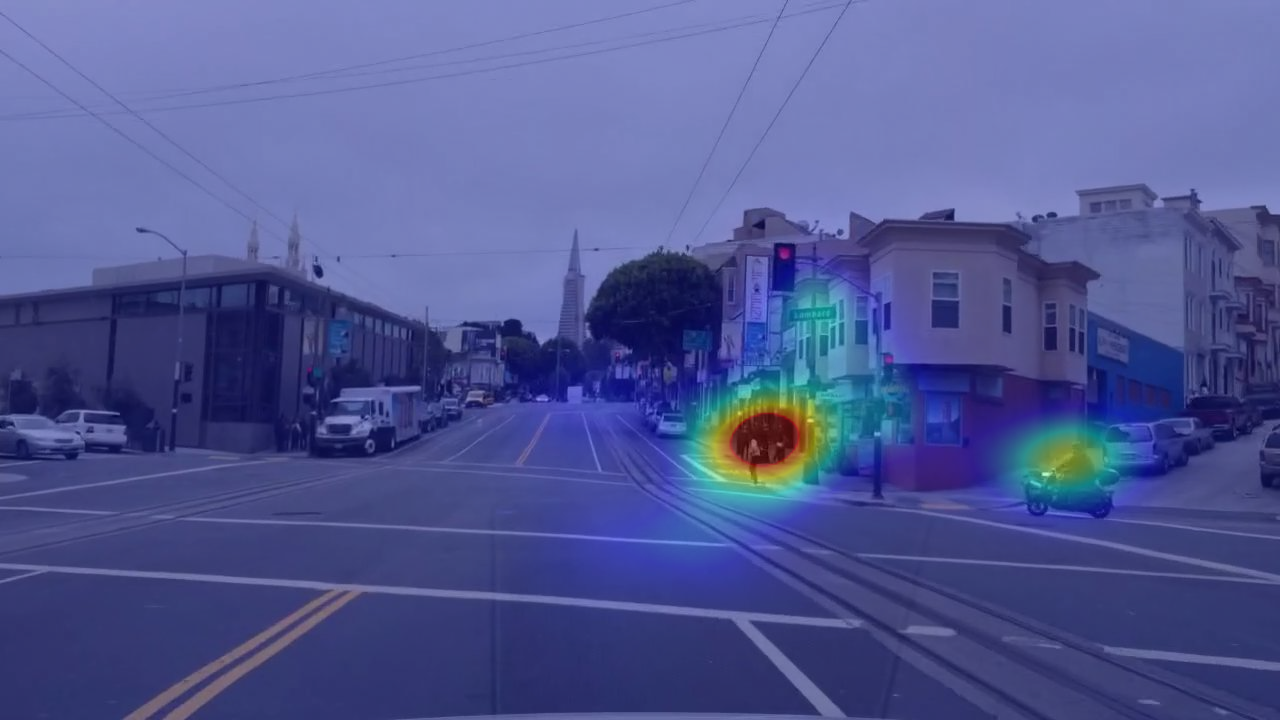} &
    \includegraphics[width=0.138\textwidth]{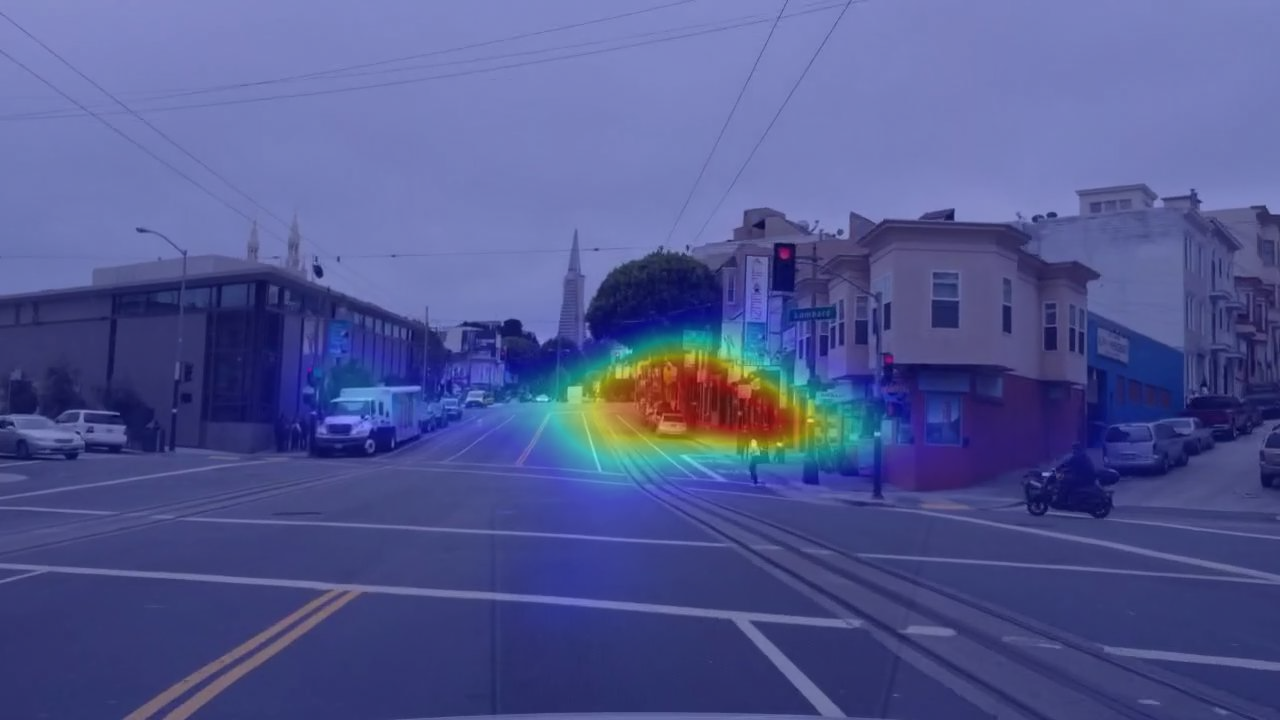} &
    \includegraphics[width=0.138\textwidth]{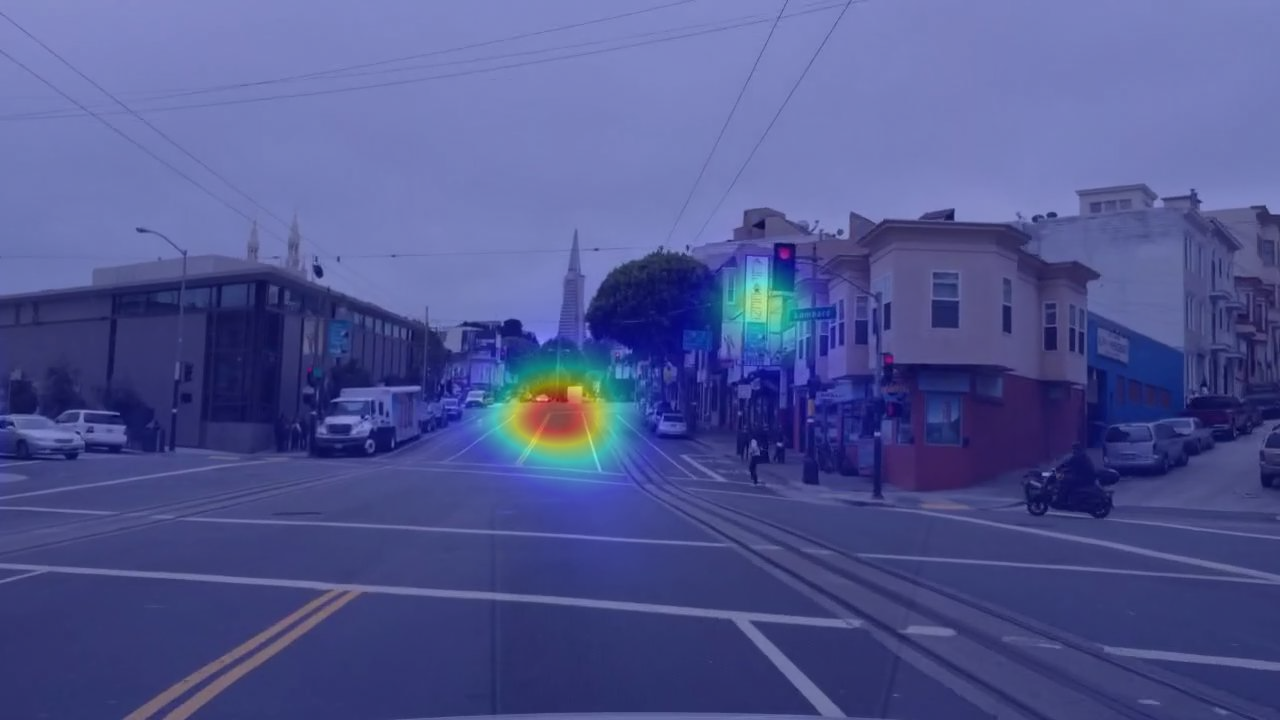} &
    \includegraphics[width=0.138\textwidth]{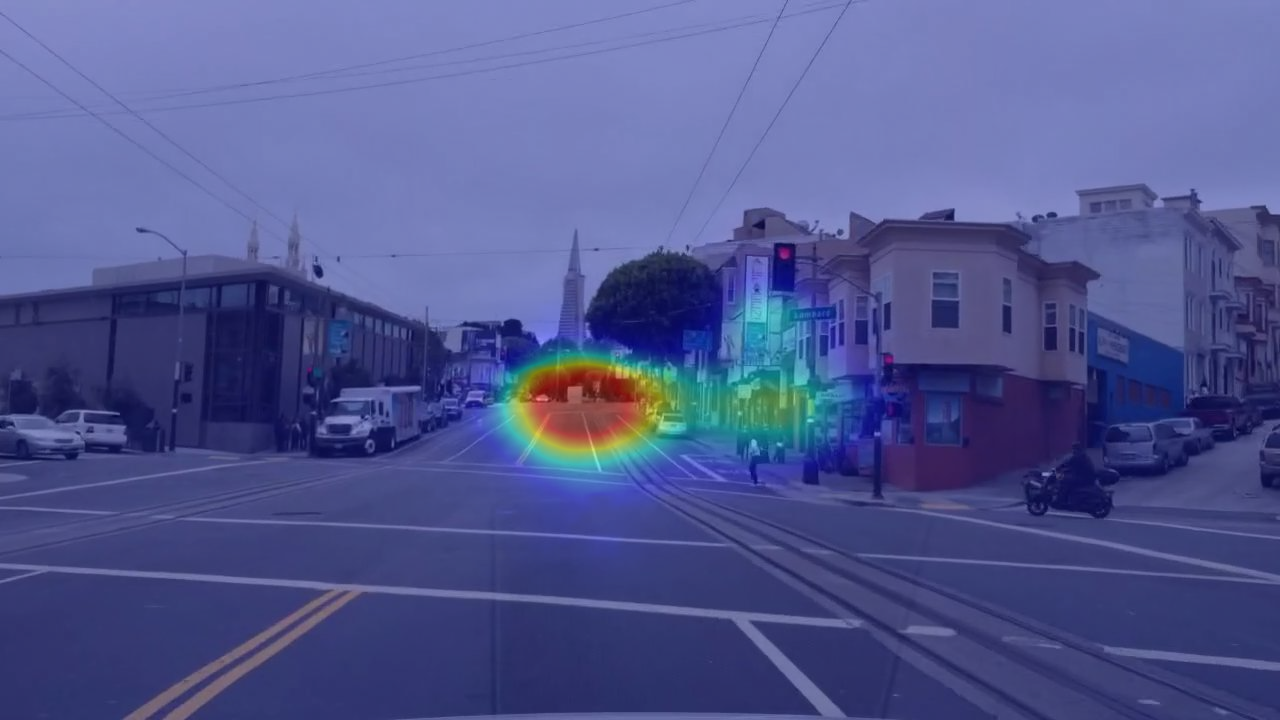} &
    \includegraphics[width=0.138\textwidth]{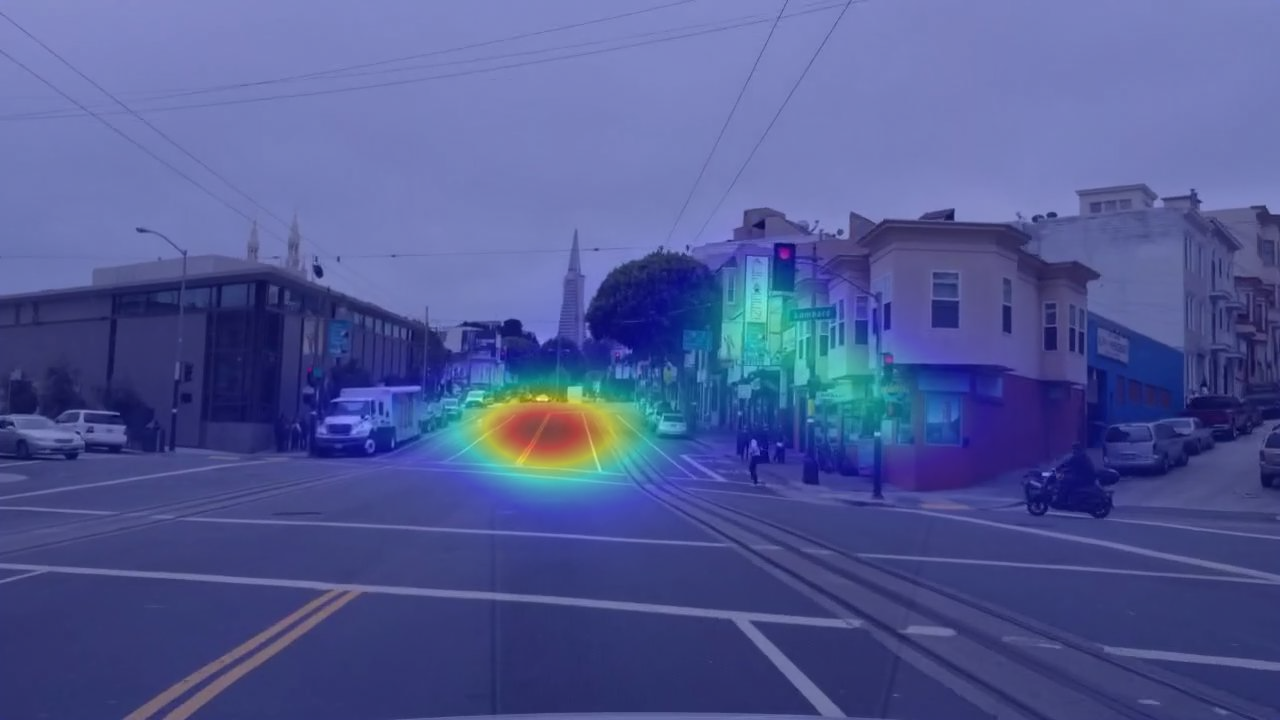}
    \\[2pt]

    \includegraphics[width=0.138\textwidth]{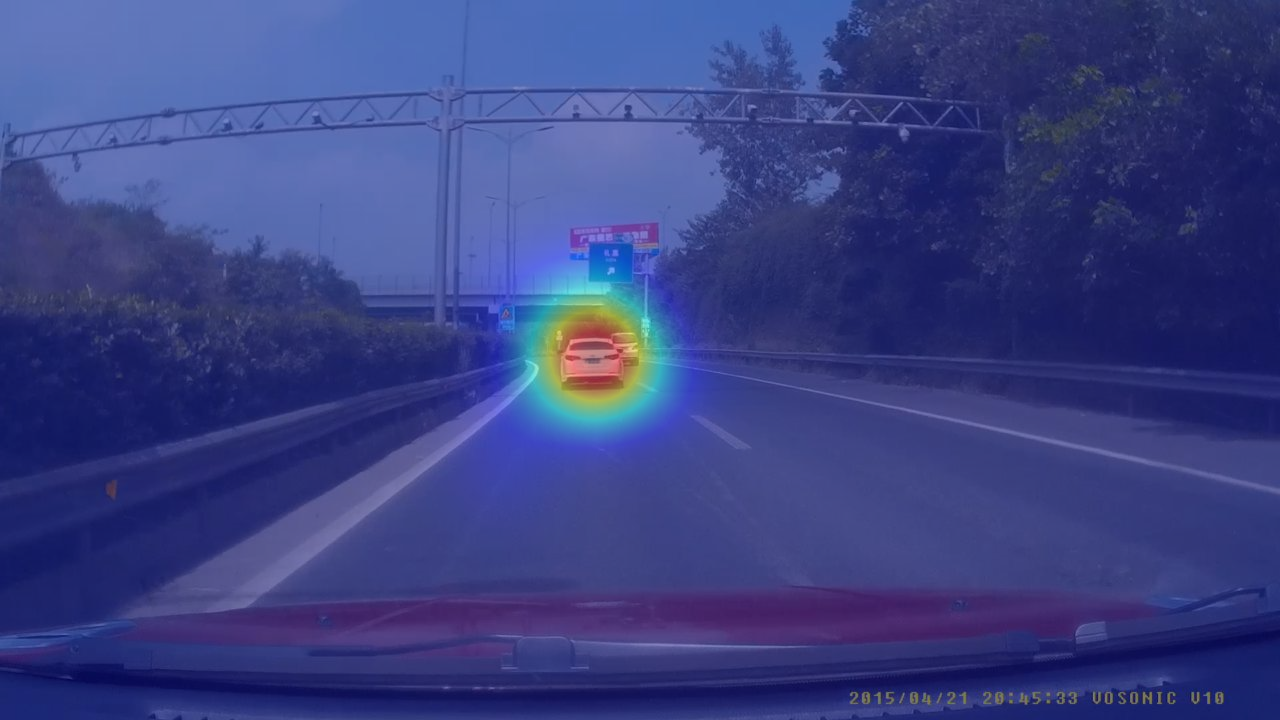} &
    \includegraphics[width=0.138\textwidth]{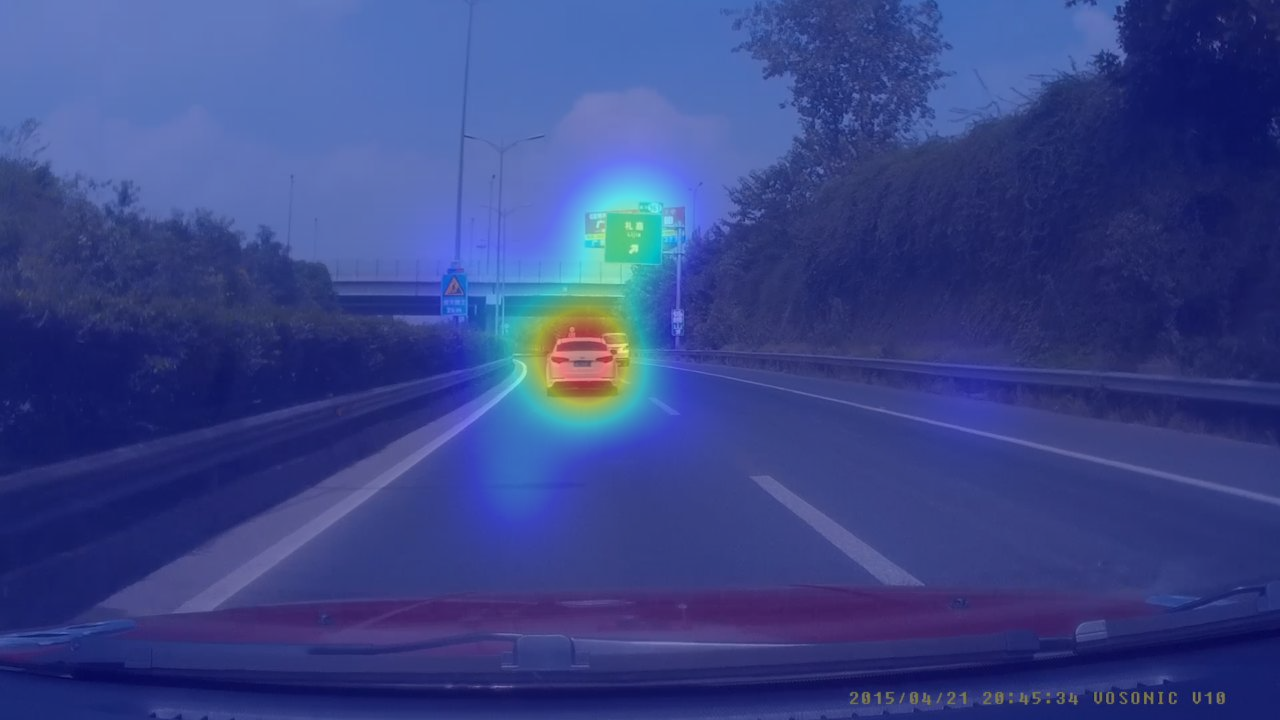} &
    \includegraphics[width=0.138\textwidth]{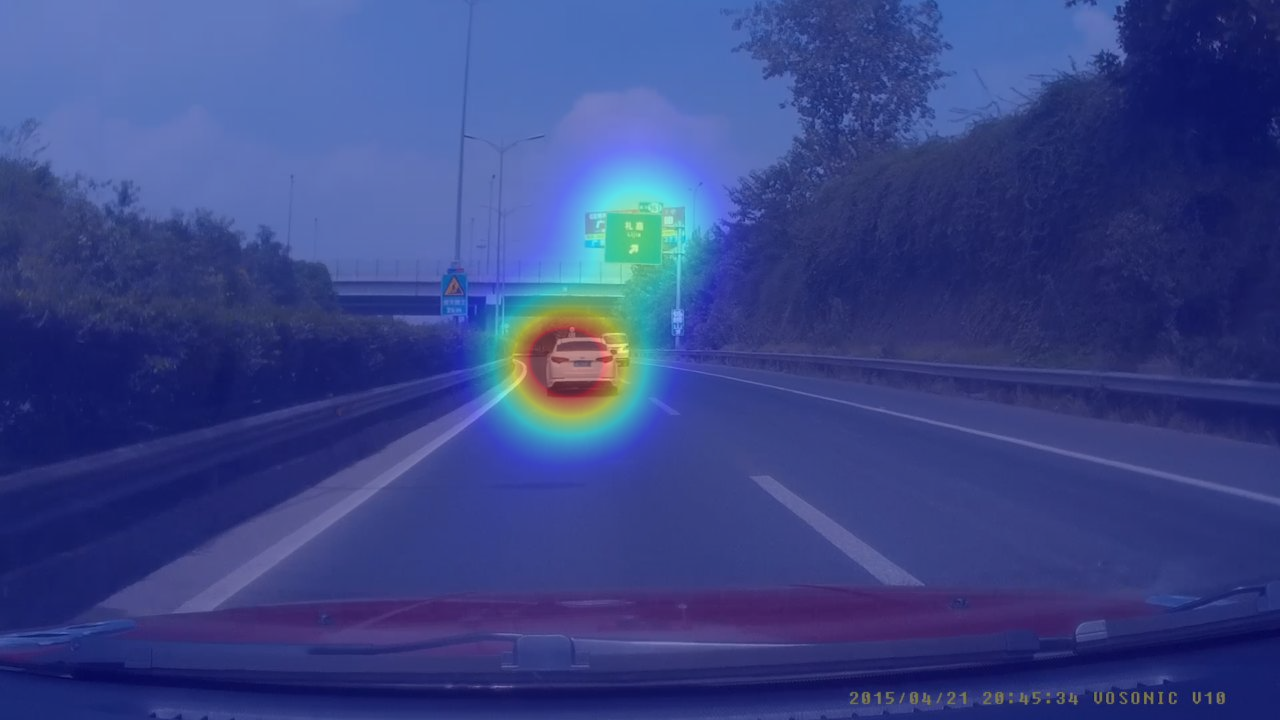} &
    \includegraphics[width=0.138\textwidth]{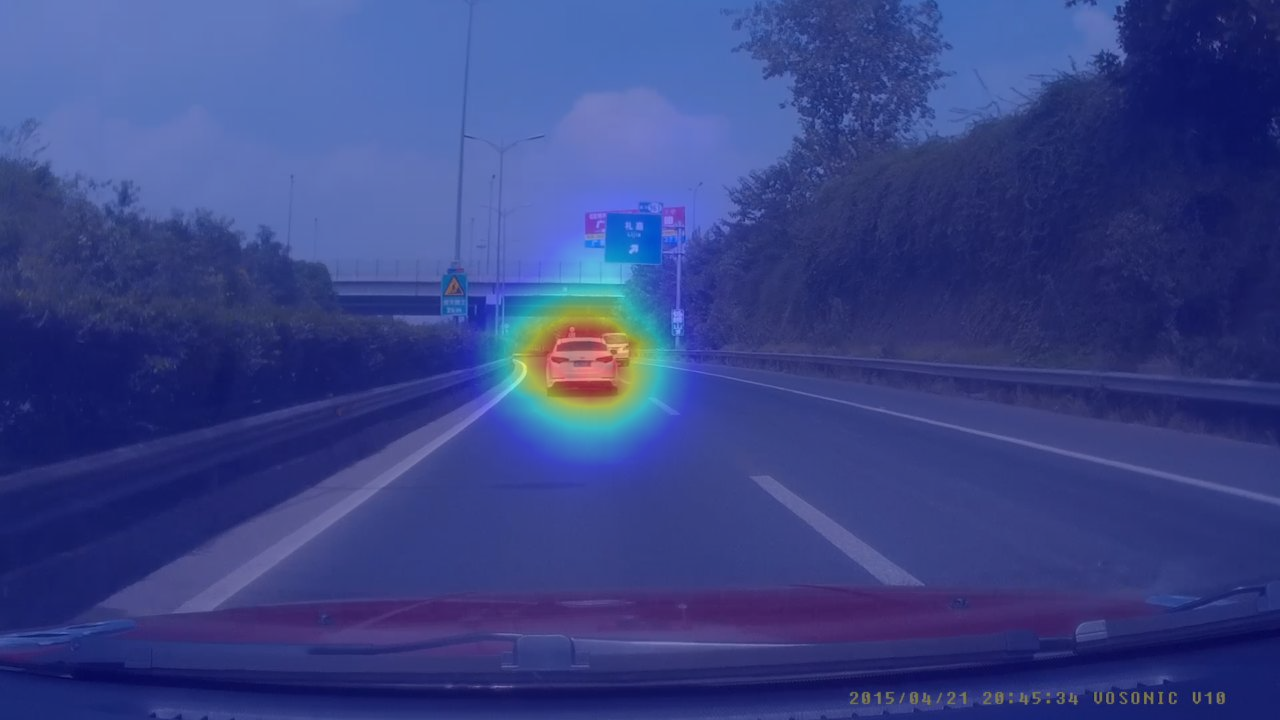} &
    \includegraphics[width=0.138\textwidth]{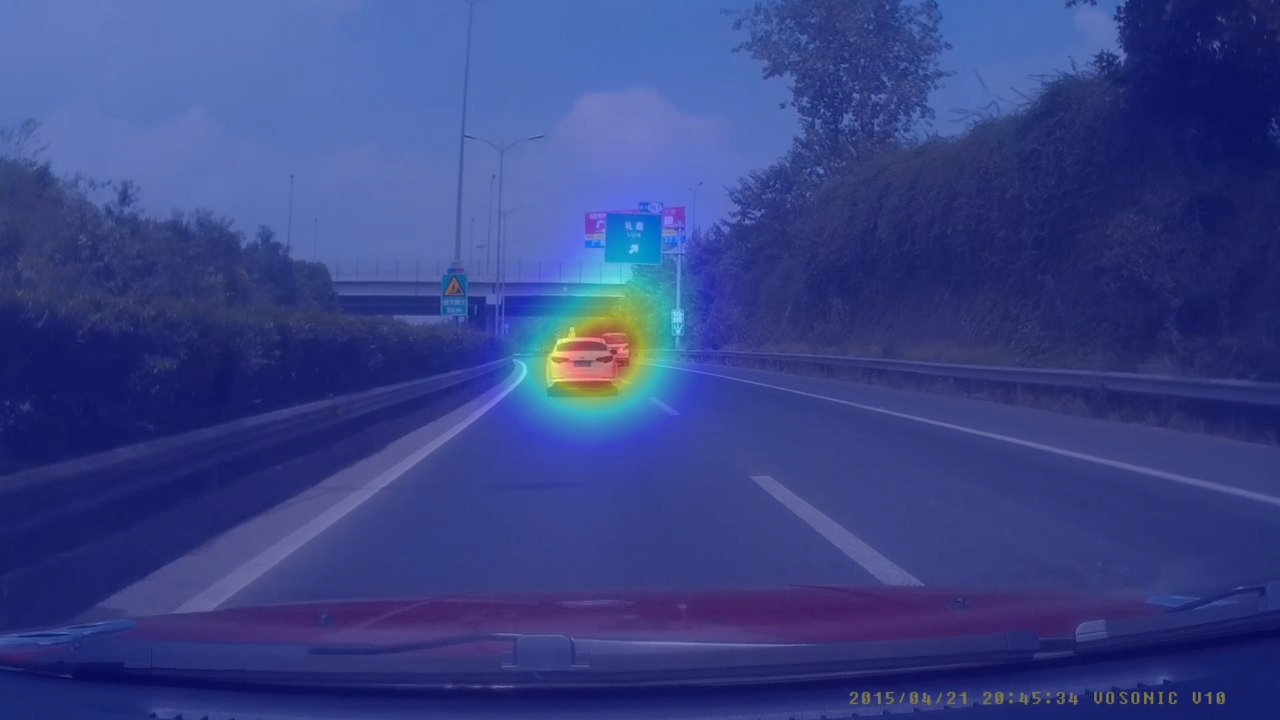} &
    \includegraphics[width=0.138\textwidth]{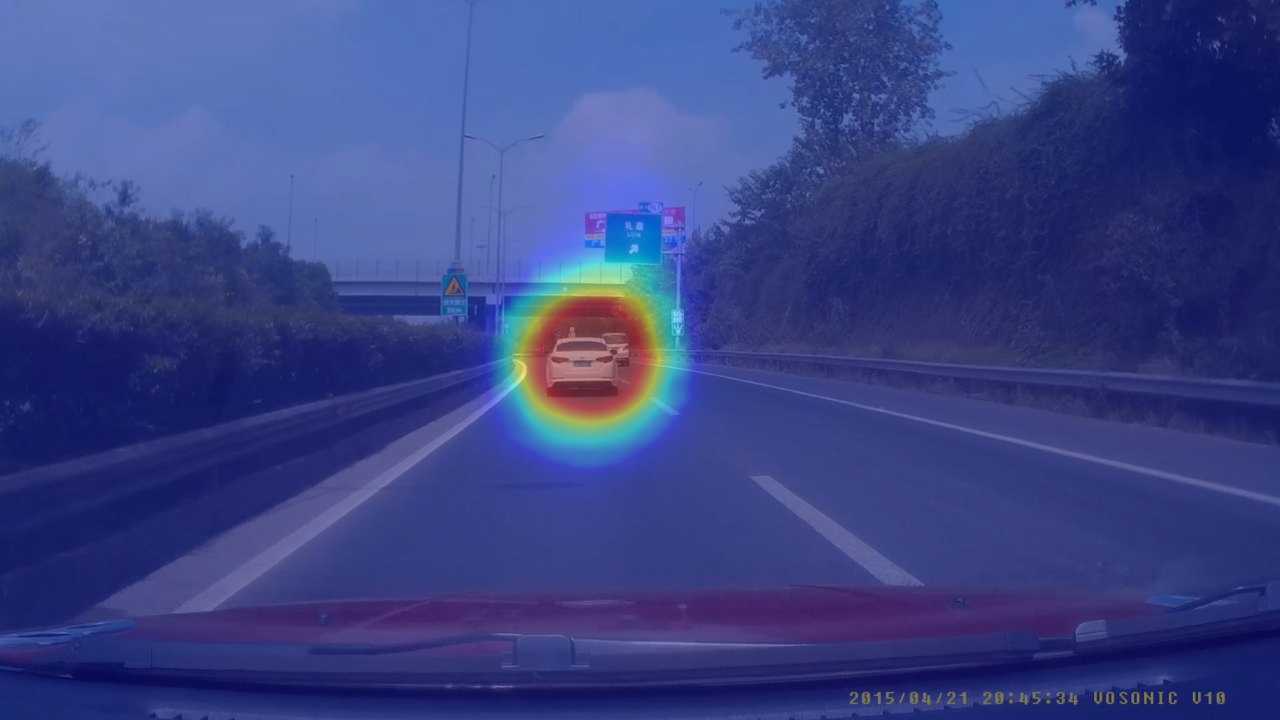} &
    \includegraphics[width=0.138\textwidth]{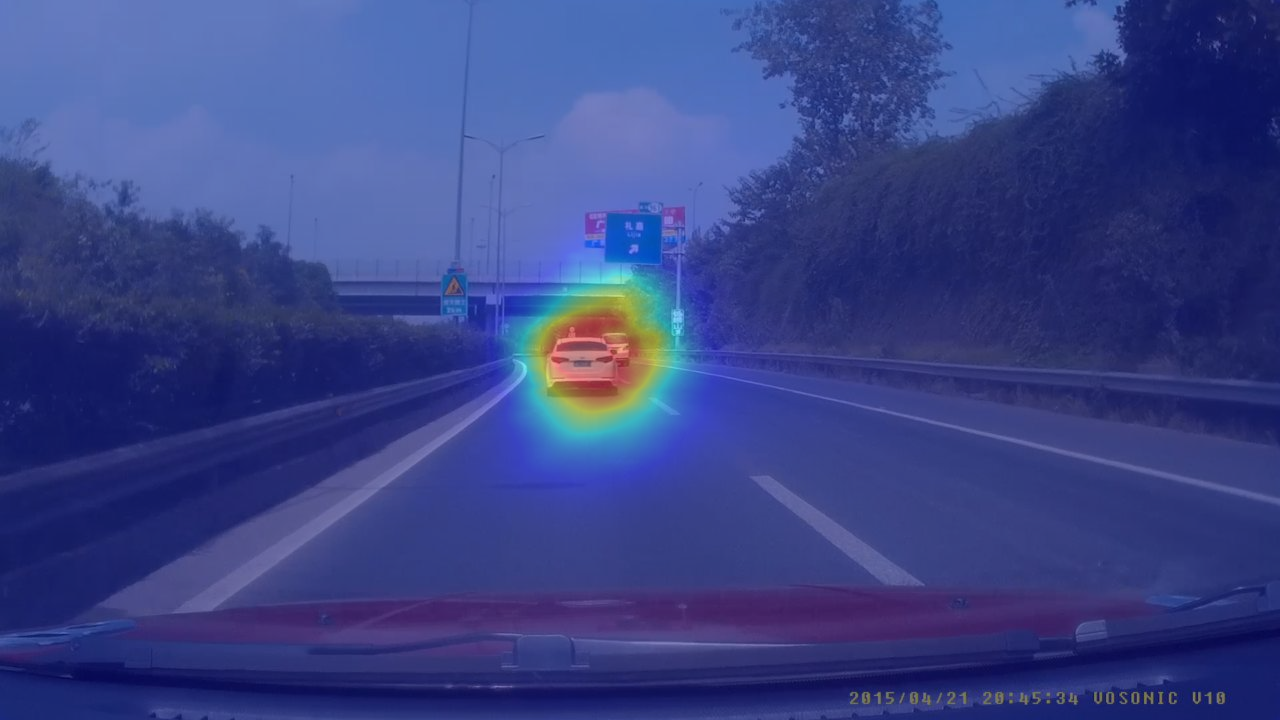}
    \end{tabular}

    \caption{ Qualitative comparison of future driver gaze anticipation on representative examples from BDD-A (first two rows) and TrafficGaze (third row).
    The first two columns show the ground-truth (GT) gaze distributions at the final observed frame
    \(t\) and the future target \(t+\Delta\), followed by predictions from tested methods. The future RGB frame is shown only for visualization and is not
    available to the models at inference time.
    }
    \label{fig:qualitative}
\end{figure*}

\paragraph{Effect of Gaze Distribution Shift}
\label{sec:js_analysis}

Prior driver-attention work has shown that gaze during normal driving often follows highly regular patterns~\cite{palazzi2018predicting,bdda}. In DR(eye)VE, driver gaze frequently exhibits a road-centered distribution~\cite{palazzi2018predicting}, while BDD-A reports that lane- and car-following situations constitute a large fraction of driving data and are associated with comparatively predictable gaze toward the roadway ahead or a leading vehicle~\cite{bdda}. These observations motivate a more fine-grained analysis of future gaze anticipation: How does model performance differ when future gaze remains similar to current gaze versus when it changes substantially? We examine this variation by quantifying current-to-future gazemap distribution change using the Jensen--Shannon (JS) divergence~\cite{61115}:
\begin{equation}  
d_{\mathrm{JS}}
=
\mathrm{JS}\left(G_t,G_{t+\Delta}\right),
\end{equation}
where larger values indicate greater dissimilarity between the current and future gaze distributions. Samples are divided independently within each dataset and anticipation horizon into four equally sized groups, from Q1 (smallest change) to Q4 (largest change). The corresponding JS distributions and quartile boundaries are provided in the supplementary material.

We additionally evaluate a current-gaze persistence diagnostic,
\begin{equation}
\hat{G}_{t+\Delta}^{\,\mathrm{cur}} = G_t,
\end{equation}
which simply propagates the current ground-truth gaze distribution to the future scene. Since \(G_t\) is unavailable to the evaluated models at inference time, persistence is used only as a diagnostic reference. 

\begin{figure*}[t]
    \centering
    \includegraphics[width=0.9\textwidth]{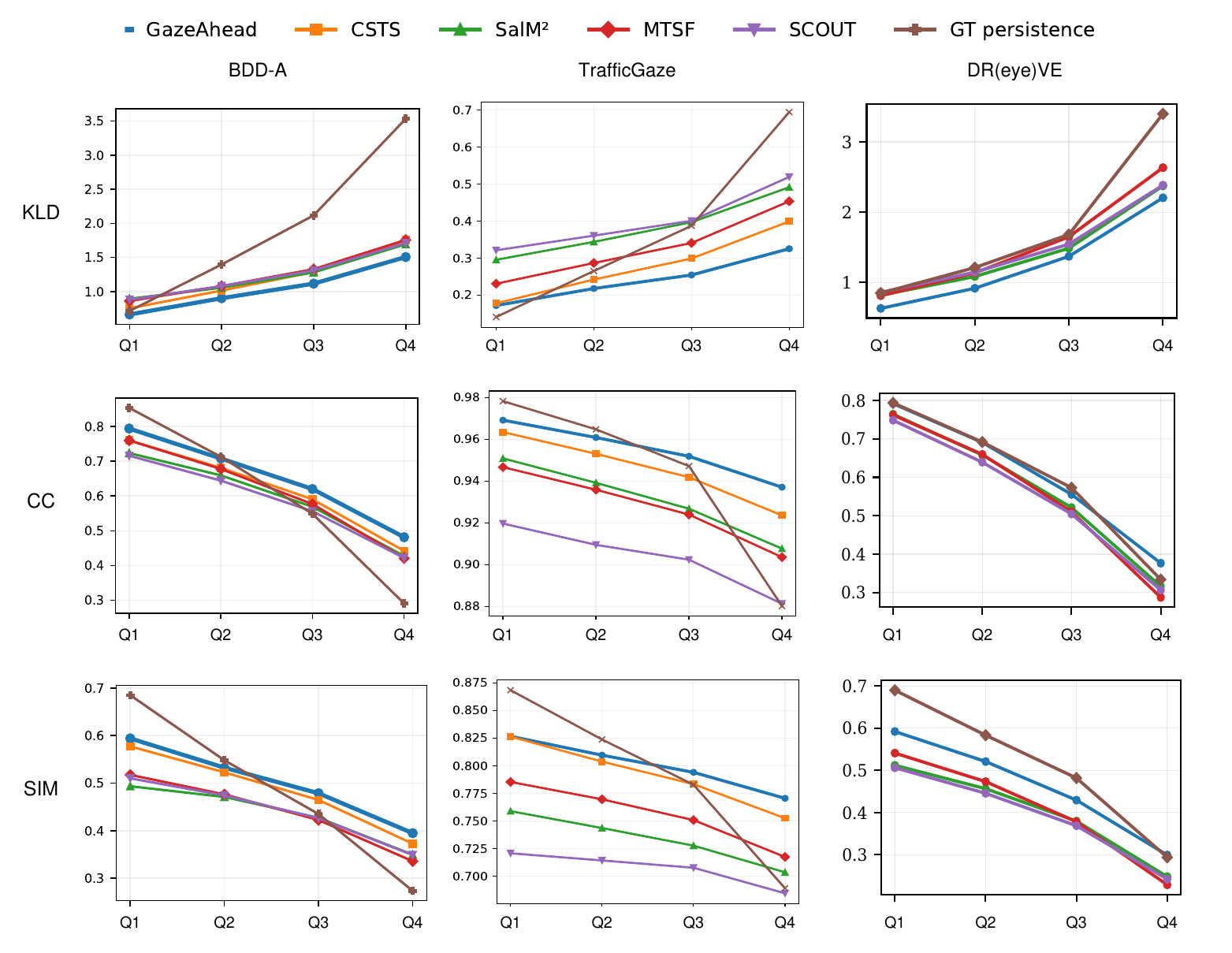}

    \caption{
    Performance across increasing current-to-future gaze-distribution change
    at the intermediate anticipation horizon on BDD-A,
    TrafficGaze, and DR(eye)VE. We report KLD, CC, and SIM, which are common to all three datasets. Q1--Q4 denote within-horizon quartiles of JS divergence. Learned baselines are shown together with the current-gaze persistence diagnostic.
    Results for the remaining anticipation horizons are provided in the
    supplementary material.
    }
    \label{fig:js_anticipation_all}
\end{figure*}

Figure~\ref{fig:js_anticipation_all} shows performance across JS-divergence quartiles, focusing at the intermediate anticipation horizon. For all methods, performance decreases consistently across all datasets as current-to-future gaze change increases. 
One possible explanation is that larger gaze changes more often correspond to transitions toward scene regions whose future relevance is less apparent from the observed visual context, making the future gaze distribution more difficult to infer from past video alone. 

The persistence diagnostic provides a complementary view. In the low-change quartiles, propagating the current gaze distribution achieves performance on par with best methods, showing that a substantial fraction of these cases can be explained by temporal continuity alone. As JS divergence increases, this assumption becomes progressively less reliable. The effect is particularly clear on BDD-A and TrafficGaze, where persistence changes from one of the strongest strategies in Q1 to substantially weaker performance in Q4. The transition is more gradual in DR(eye)VE: persistence decreases with increasing JS divergence but remains competitive on CC and SIM even in the higher-change quantiles. Overall, our analysis of gaze persistence demonstrates a transition from gaze patterns dominated by temporal continuity (Q1) toward cases in which the future distribution cannot be well approximated by simply retaining the current gaze (Q4), which is more pronounced in BDD-A and TrafficGaze. 

\begin{figure*}[t]
    \centering

    \includegraphics[width=0.85\textwidth]{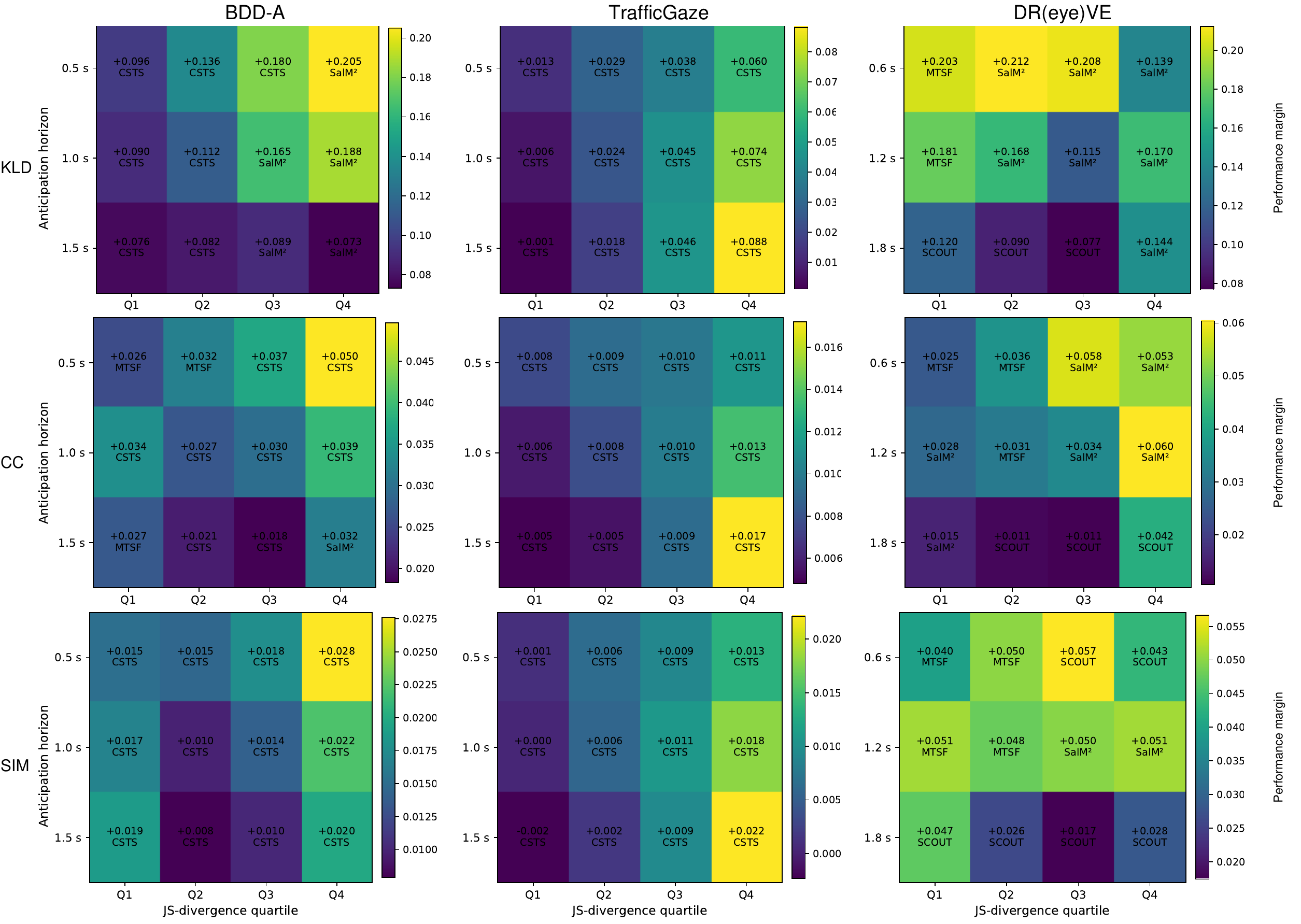}

    \caption{
    Absolute performance margin of GazeAhead over the strongest competing
    baseline across anticipation horizons and JS-divergence quartiles on
    BDD-A, TrafficGaze, and DR(eye)VE.
    Positive values indicate an advantage for GazeAhead. Each cell reports
    the performance margin and the strongest competing method for that
    condition.
    }
    \label{fig:js_gain_all}
\end{figure*}

We next examine whether GazeAhead's advantage over the competing learned methods is preserved across different levels of gaze-distribution change and anticipation horizons. 
Figure ~\ref{fig:js_gain_all} shows the absolute KLD, CC, and SIM margins of GazeAhead over the strongest competing baseline for each gaze-change level and anticipation horizon. The current-gaze persistence diagnostic is excluded from this comparison. We define the margins as $\Delta_{\mathrm{KLD}} = \mathrm{KLD}_{b^*} - \mathrm{KLD}_{\mathrm{GA}}$, $\Delta_{\mathrm{CC}} = \mathrm{CC}_{\mathrm{GA}} - \mathrm{CC}_{b^*}$, $\Delta_{\mathrm{SIM}} = \mathrm{SIM}_{\mathrm{GA}} - \mathrm{SIM}_{b^*}$,
where \(b^*\) denotes the strongest competing baseline for the corresponding metric and condition. Positive values therefore consistently indicate an advantage for GazeAhead.








GazeAhead outperforms the strongest baseline in nearly all dataset, horizon, and JS-divergence quartile combinations, including Q4, where anticipation is hardest. Its CC margin is larger in Q4 than Q1 at every horizon across all three datasets; SIM follows this pattern in eight of nine combinations. The margins do not increase monotonically across quartiles, and KLD shows no consistent trend. These results indicate that GazeAhead’s gains extend beyond stable gaze patterns, with larger CC and SIM improvements when future gaze changes substantially.




\paragraph{Ablations}
\label{sec:ablations}

We ablate the three main design choices of GazeAhead on all datasets. \emph{Final layer only} replaces the multi-depth Drive-JEPA representation with features from the final encoder layer. \emph{w/o Temporal Attention} removes temporal self-attention and initializes future forecasting directly from the final observed feature. \emph{Feed-forward rollout} replaces the recurrent ConvLSTM rollout with stage-specific residual blocks, with progressively deeper representations decoded at successive future horizons. All remaining components, supervision, training settings, and the shared gaze decoder are kept unchanged. Table~\ref{tab:ablations} reports results averaged across the three anticipation horizons on each dataset; complete horizon-wise results are provided in the supplementary material.

\begin{table*}[t]
\centering
\caption{
Ablation of the main GazeAhead components, averaged across anticipation horizons. Bold indicates the best result at the displayed precision. See full horizon-wise results in the supplementary material.
}
\label{tab:ablations}
\scriptsize
\setlength{\tabcolsep}{1.4pt}
\begin{tabular}{lcccccccccccc}
\toprule
& \multicolumn{3}{c}{\textbf{BDD-A}}
& \multicolumn{6}{c}{\textbf{TrafficGaze}}
& \multicolumn{3}{c}{\textbf{DR(eye)VE}} \\
\cmidrule(lr){2-4}
\cmidrule(lr){5-10}
\cmidrule(lr){11-13}

\textbf{Variant}
& KLD $\downarrow$ & CC $\uparrow$ & SIM $\uparrow$
& KLD $\downarrow$ & CC $\uparrow$ & SIM $\uparrow$
& NSS $\uparrow$ & AUC-J $\uparrow$ & AUC-B $\uparrow$
& KLD $\downarrow$ & CC $\uparrow$ & SIM $\uparrow$ \\
\midrule

Final layer only
& 1.056 & 0.649 & 0.503
& 0.250 & 0.953 & \best{0.803}
& 6.000 & 0.975 & 0.925
& 1.310 & 0.600 & 0.438 \\

w/o Temporal Attention
& 1.045 & 0.652 & 0.501
& 0.243 & \best{0.955} & \best{0.803}
& \best{6.003} & 0.976 & 0.929
& 1.318 & 0.602 & 0.440 \\

Feed-forward rollout
& 1.042 & 0.652 & \best{0.504}
& 0.270 & 0.954 & 0.782
& 5.857 & 0.976 & 0.929
& 1.318 & 0.602 & 0.444 \\

\midrule

\textbf{GazeAhead}
& \best{1.039} & \best{0.654} & 0.501
& \best{0.242} & \best{0.955} & 0.800
& 5.981 & \best{0.977} & \best{0.930}
& \best{1.280} & \best{0.604} & \best{0.459} \\

\bottomrule
\end{tabular}
\end{table*}

Multi-layer features consistently improve KLD and CC over the final-layer-only variant at every dataset--horizon combination, reducing horizon-averaged KLD by \(1.6\%\), \(3.1\%\), and \(2.3\%\) on BDD-A, TrafficGaze, and DR(eye)VE, respectively; SIM gains are mixed. Temporal self-attention reduces KLD at every horizon, with the clearest benefit on DR(eye)VE: removing it increases average KLD from \(1.280\) to \(1.318\) and decreases SIM from \(0.459\) to \(0.440\). This may reflect its sparse observations, where eight frames span \(4.2\)~s, compared with \(0.5\)~s on the other datasets. Recurrent rollout outperforms feed-forward residual rollout across all six metrics and horizons on TrafficGaze, reducing KLD by \(9.3\)--\(12.1\%\) and improving NSS by \(2.0\)--\(2.2\%\). On DR(eye)VE, it reduces KLD by \(2.6\)--\(3.3\%\) and consistently improves CC and SIM, while both strategies perform comparably on BDD-A. The complete model achieves the lowest horizon-averaged KLD on all three datasets.

\section{Conclusion}

In this work, we introduced GazeAhead, a video-only framework for anticipating driver gaze distributions at multiple future horizons from observed egocentric video. GazeAhead combines driving-pretrained predictive representations with temporal self-attention and recurrent latent forecasting to model how driver attention evolves as the scene develops. Across BDD-A, TrafficGaze, and DR(eye)VE, GazeAhead achieves consistent improvements in distribution-level gaze prediction, with the lowest KLD and the best or tied-best CC and SIM across the evaluated horizons. Our analysis of current-to-future gaze-distribution change further shows that these gains are highest when future gaze changes substantially from its current distribution. Ablations confirm that each of the three main components (multi-layer features, temporal self-attention, and recurrent rollout) contributes to the full model’s performance. Future work should improve robustness at longer anticipation horizons and under larger gaze-distribution changes, and evaluate whether anticipated gaze provides measurable benefits for downstream tasks such as risk anticipation and attention-aware scene understanding.
\paragraph{LLM Usage Statement.}
We used ChatGPT for language and grammar checks during manuscript preparation. The authors reviewed and verified the resulting text and take full responsibility for all scientific~claims.
 {
     \small
     \bibliographystyle{ieeenat_fullname}
     \bibliography{main}
 }


\clearpage
\onecolumn
\setcounter{page}{1}



\begin{center}
    {\LARGE\bfseries GazeAhead: Future Gaze Anticipation in Driving Scenes\par}
    \vspace{0.4em}
    {\Large\bfseries Supplementary Material\par}
\end{center}
\vspace{1.5em}

This supplementary material provides additional implementation details,
complete ablation results, performance analysis across anticipation horizons,
extended JS-analysis experiments, and additional qualitative
results for GazeAhead.

\section{Experimental Protocol}
\label{sec:supp_protocol}

BDD-A and TrafficGaze have a native frame rate of 30 fps; the anticipation horizons of 0.5, 1.0, and 1.5 s therefore correspond to target offsets of \(+15\), \(+30\), and \(+45\) frames, respectively. In DR(eye)VE, the released data are temporally sampled at approximately 0.6 s between consecutive frames as a consequence of the dataset's original processing protocol. Accordingly, we operate directly on this provided temporal resolution, and the anticipation horizons of 0.6, 1.2, and 1.8 s correspond to the first, second, and third future frames, respectively.

For the main quantitative results on BDD-A and TrafficGaze reported in Tables 2 and 3 (main paper), GazeAhead uses eight observed frames sampled at indices \((t-15,t-13,t-11,t-9,t-6,t-4,t-2,t)\), spanning the common 0.5-s observation window used by methods that take a sequence of observed frames as input. For the DR(eye)VE results reported in Table 2 (main paper), consecutive frames in the provided temporally subsampled sequence are already separated by approximately 0.6~s. We therefore use eight consecutive available frames, \((t-7,t-6,t-5,t-4,t-3,t-2,t-1,t)\), resulting in an observed temporal context of approximately 4.2~s for GazeAhead.

For the main quantitative results reported in Tables 2 and 3 (main paper), training and validation samples are generated with a stride of 4 source-video frames on BDD-A and TrafficGaze, such that consecutive samples advance by four frames. On DR(eye)VE, we use a stride of 1 on the temporally subsampled sequence. These strides are applied consistently to GazeAhead and all evaluated baselines. They are not applied at test time; evaluation uses all valid samples from the official test split.

For BDD-A and DR(eye)VE, we use the gaze maps provided with each dataset. For TrafficGaze, which provides raw fixation annotations rather than precomputed gaze maps, we construct the gaze maps following the dataset's reference implementation. Specifically, fixation locations are converted to spatial maps using Gaussian smoothing with $\sigma=40$ and each resulting map is normalized independently to \([0,1]\). For all three datasets, a sample is excluded from training and evaluation when valid gaze supervision is unavailable for the required target frame. This occurs when no gaze
map is provided for BDD-A or DR(eye)VE, or when no fixation points are available to construct the target gaze map for TrafficGaze.

Each method is trained at its native spatial resolution and retains its
native visual preprocessing. As stated in the main paper, for evaluation all
predicted gaze maps are bilinearly resized to a common dataset-specific
resolution before metric computation: $768\times1024$ for BDD-A,
$720\times1280$ for TrafficGaze, and $1080\times1920$ for DR(eye)VE.

\section{Implementation Details}
\label{sec:supp_implementation}

The implementation used for the experiments in this work is publicly available at
\url{https://github.com/dionkrith/GazeAhead.git}.

\subsection{Architecture Configuration}
\label{sec:supp_architecture}

GazeAhead uses a ViT-Large V-JEPA encoder pretrained on driving footage
(Drive-JEPA) and extracts representations from four intermediate encoder
layers. The corresponding feature maps are concatenated channel-wise and
projected to a 128-dimensional latent space using a $1\times1$ convolution
followed by GroupNorm and GELU. Two temporal self-attention blocks aggregate
the observed representations independently at each spatial location. The
resulting representation initializes a ConvLSTM-based recurrent rollout,
which evolves the latent state over three future steps using the residual
update described in the main paper. A shared progressive spatial decoder
maps each future latent state to a gaze distribution.

Table~\ref{tab:supp_model_config} summarizes the architectural
hyperparameters used in all experiments.

\begin{table}[!htbp]
\centering
\caption{Architecture configuration of GazeAhead.}
\label{tab:supp_model_config}
\small
\begin{tabular}{ll}
\toprule
\textbf{Hyperparameter} & \textbf{Value} \\
\midrule
Drive-JEPA backbone & ViT-Large \\
Encoder layers & $[5,11,17,23]$ \\
Encoder feature dimension & 1024 \\
Patch size & $16\times16$ \\
Tubelet size & 2 frames \\
Latent dimension & 128 \\
Temporal-attention blocks & 2 \\
Attention heads & 4 \\
Attention dropout & 0.1 \\
ConvLSTM hidden dimension & 128 \\
ConvLSTM kernel size & $3\times3$ \\
Future rollout steps & 3 \\
Decoder upsampling stages & 4 \\
LoRA target modules & QKV projections \\
LoRA rank $r$ & 8 \\
LoRA scaling $\alpha$ & 16 \\
LoRA dropout & 0.05 \\
\bottomrule
\end{tabular}
\end{table}

\subsection{Optimization and Training}
\label{sec:supp_training}

The pretrained Drive-JEPA encoder weights remain frozen, with LoRA adapters inserted into the packed query-key-value projections; the LoRA parameters and all remaining GazeAhead modules are trained jointly. We use a polynomial learning-rate schedule decaying
to zero and early stopping with a patience of five validation checks.
Training is performed in full precision without mixed-precision/AMP.
Experiments were conducted using a local NVIDIA GeForce RTX 3090 (24 GB)
workstation and a single NVIDIA GH200 Grace Hopper GPU node on roihu
supercomputer in Finland.

\section{Baseline Adaptation Details}
\label{sec:supp_baselines}

MTSF, SCOUT, and SalM$^2$ produce a single gaze map per forward pass and do
not natively predict multiple future gaze maps jointly. We therefore train a
separate model for each evaluated anticipation horizon. For these methods, we
preserve the official architectures, loss functions, and optimization
settings, modifying only the target supervision from current gaze to the
corresponding future gaze map. MTSF and SCOUT retain their native 16-frame
inputs, while SalM$^2$ retains its native single-frame input at time $t$.
For SCOUT, we use its vision-only configuration to maintain the same
video-only input setting as GazeAhead. Official pretrained visual backbones
are retained where applicable.

CSTS and Deep Future Gaze (DFG), in contrast, natively predict sequences of
future gaze maps. Their native multi-output formulations are retained, with
the multi-horizon supervision and evaluated output positions adapted to the
sampling protocol of each dataset as described below.

\subsection{BDD-A and TrafficGaze}

For MTSF and SCOUT, the native 16-frame input consists of the consecutive
frames from $t-15$ to $t$ and thus spans 0.5 s of observed video.
CSTS natively uses eight observed frames and supervises eight future gaze
maps. To align its observation window with the 0.5-s protocol while
preserving eight input frames, we sample the observed frames at indices
$(t-15,t-13,t-11,t-9,t-6,t-4,t-2,t)$. For future supervision, we use target frames at indices $(t+2,t+8,t+15,t+20,t+25,t+30,t+38,t+45)$, preserving eight distinct target positions
while ensuring that the evaluation horizons $t+15$, $t+30$, and $t+45$ are
represented exactly.

For the vision-only CSTS configuration, the audio branch and associated
audio-visual contrastive objective are removed. In preliminary experiments,
retaining the original CSTS gaze loss resulted in substantially poorer
performance on BDD-A and TrafficGaze. Unlike the standard forward-KLD
formulation used by GazeAhead, SCOUT, and MTSF, the original CSTS
implementation optimizes
$D_{\mathrm{KL}}(P_{\mathrm{pred}}\|P_{\mathrm{gt}})$.
We therefore replace it with
$D_{\mathrm{KL}}(P_{\mathrm{gt}}\|P_{\mathrm{pred}})$,
while otherwise retaining the native CSTS eight-output supervision. One
possible explanation for the observed degradation is the direction of the
KL divergence. Reverse KL is more mode-seeking, since regions assigned
little predicted probability contribute little to the objective even when
they contain ground-truth gaze mass. Forward KLD instead directly penalizes
missing probability mass in the ground-truth distribution, which may
transfer better to broader and potentially multi-modal gaze distributions.

DFG takes a single observed frame and predicts a fixed sequence of 32 future
gaze maps. At 30 fps, this sequence reaches approximately 1.0 s into the
future and therefore does not cover the 45-frame (1.5-s) horizon. We report
DFG at 0.5 and 1.0 s only, using the outputs corresponding to offsets 15 and
30, respectively. Its native architecture and training objective are
retained, and the model is fine-tuned from its official pretrained generator.

\subsection{DR(eye)VE}

MTSF, SCOUT, and SalM$^2$ follow the same single-horizon protocol described
above and are trained separately for each of the three evaluation horizons.
MTSF and SCOUT retain their native 16-frame inputs, corresponding to a
9.0-s observation span under this temporal sampling, while SalM$^2$ retains
its single-frame input.

DFG retains its native 32-output future sequence and is trained using the
full sequence supervision. We evaluate only its first, second, and third
outputs, corresponding to 0.6, 1.2, and 1.8 s, respectively. CSTS is not reported on DR(eye)VE. CSTS natively supervises eight distinct
future target positions within its prediction window. Under the temporally
subsampled DR(eye)VE protocol, however, the evaluated 0.6--1.8 s window
contains only three distinct future steps. Retaining eight distinct CSTS
supervision targets would therefore require extending its supervision beyond
the evaluated prediction window. We did not introduce this additional
dataset-specific temporal extension and therefore omit CSTS from the
DR(eye)VE comparison.

\section{Additional Experimental Results}

\subsection{Ablation Results}
\label{sec:supp_ablations}

Table 4 in the main paper summarizes the contribution of each GazeAhead component using performance averaged across anticipation horizons. Here, we extend that analysis by comparing the complete model with each corresponding variant at individual horizons on BDD-A, TrafficGaze, and DR(eye)VE in Tables~\ref{tab:supp_ablation_bdda}, \ref{tab:supp_ablation_traffic}, and~\ref{tab:supp_ablation_dreyeve}, respectively. Comparing GazeAhead with the \emph{Final layer only} variant isolates the contribution of the multi-depth Drive-JEPA representation. GazeAhead achieves lower KLD and higher CC at every horizon on all three datasets. Relative to the final-layer-only variant, the KLD reduction ranges from \(1.2\%{-}3.1\%\) on BDD-A, \(2.1\%{-}3.7\%\) on TrafficGaze, and \(2.1\%{-}2.4\%\) on DR(eye)VE. The effect on SIM is less uniform: GazeAhead consistently improves SIM on DR(eye)VE, whereas the final-layer-only variant is competitive or slightly better on BDD-A and TrafficGaze. Thus, the main benefit of combining multiple encoder depths is most consistently reflected in KLD and CC.

Comparing GazeAhead with the \emph{w/o Temporal Attention} variant isolates the contribution of temporal self-attention. GazeAhead obtains lower KLD at every horizon on all three datasets, with the largest differences on DR(eye)VE: compared with the \emph{w/o Temporal Attention} variant, GazeAhead reduces KLD by \(2.2\%\), \(3.0\%\), and \(3.4\%\) at \(0.6\), \(1.2\), and \(1.8\)~s, respectively. The differences are smaller on BDD-A and TrafficGaze, indicating that the benefit of temporal attention is particularly pronounced for DR(eye)VE, where the observed sequence spans a substantially longer temporal interval. Finally, comparing GazeAhead with the \emph{Feed-forward rollout} variant isolates the effect of recurrent future forecasting. On TrafficGaze, recurrent rollout improves all six metrics at every horizon, reducing KLD by \(12.1\%\), \(10.3\%\), and \(9.3\%\) and increasing NSS by \(2.0\%{-}2.2\%\). On DR(eye)VE, GazeAhead reduces KLD by \(2.6\%{-}3.3\%\) relative to the feed-forward variant and improves both CC and SIM at all horizons. On BDD-A, the two rollout strategies are more comparable: GazeAhead achieves lower KLD and higher CC at \(0.5\) and \(1.0\)~s, while the feed-forward rollout is marginally better in KLD and CC at \(1.5\)~s and achieves slightly higher SIM at all three horizons. Overall, the complete GazeAhead configuration provides the most consistent performance across datasets and anticipation horizons, with particularly robust improvements in KLD despite isolated advantages of individual ablated variants on specific metrics.

\begin{table*}[t]
\centering
\caption{
Horizon-wise 
ablation results on BDD-A. Bold indicates the best result
at each anticipation horizon.
}
\label{tab:supp_ablation_bdda}
\scriptsize
\setlength{\tabcolsep}{2.2pt}
\begin{tabular}{lccccccccc}
\toprule
& \multicolumn{3}{c}{\textbf{0.5 s}}
& \multicolumn{3}{c}{\textbf{1.0 s}}
& \multicolumn{3}{c}{\textbf{1.5 s}} \\
\cmidrule(lr){2-4}
\cmidrule(lr){5-7}
\cmidrule(lr){8-10}

\textbf{Variant}
& KLD $\downarrow$ & CC $\uparrow$ & SIM $\uparrow$
& KLD $\downarrow$ & CC $\uparrow$ & SIM $\uparrow$
& KLD $\downarrow$ & CC $\uparrow$ & SIM $\uparrow$ \\
\midrule

Final layer only
& 0.9854 & 0.6740 & 0.5210
& 1.0412 & 0.6501 & 0.5030
& 1.1082 & 0.6247 & \best{0.4849} \\

w/o Temporal Attention
& 0.9747 & 0.6772 & 0.5199
& 1.0301 & 0.6534 & 0.5013
& 1.0962 & 0.6280 & 0.4829 \\

Feed-forward rollout
& 0.9705 & 0.6763 & \best{0.5222}
& 1.0308 & 0.6523 & \best{0.5039}
& \best{1.0910} & \best{0.6292} & 0.4847 \\

\midrule

\textbf{GazeAhead}
& \best{0.9549} & \best{0.6798} & 0.5214
& \best{1.0249} & \best{0.6551} & 0.5017
& 1.0949 & 0.6280 & 0.4810 \\

\bottomrule
\end{tabular}
\end{table*}

\begin{table*}[t]
\centering
\caption{
Horizon-wise ablation results on TrafficGaze. Bold indicates the best result
at each anticipation horizon.
}
\label{tab:supp_ablation_traffic}
\scriptsize
\setlength{\tabcolsep}{1.2pt}
\begin{tabular}{lcccccccccccccccccc}
\toprule
& \multicolumn{6}{c}{\textbf{0.5 s}}
& \multicolumn{6}{c}{\textbf{1.0 s}}
& \multicolumn{6}{c}{\textbf{1.5 s}} \\
\cmidrule(lr){2-7}
\cmidrule(lr){8-13}
\cmidrule(lr){14-19}

\textbf{Variant}
& KLD $\downarrow$ & CC $\uparrow$ & SIM $\uparrow$
& NSS $\uparrow$ & AUC-J $\uparrow$ & AUC-B $\uparrow$
& KLD $\downarrow$ & CC $\uparrow$ & SIM $\uparrow$
& NSS $\uparrow$ & AUC-J $\uparrow$ & AUC-B $\uparrow$
& KLD $\downarrow$ & CC $\uparrow$ & SIM $\uparrow$
& NSS $\uparrow$ & AUC-J $\uparrow$ & AUC-B $\uparrow$ \\
\midrule

Final layer only
& 0.2278 & 0.9573 & \best{0.8081}
& \best{6.0389} & 0.9740 & 0.9280
& 0.2507 & 0.9533 & \best{0.8047}
& 5.9992 & 0.9760 & 0.9242
& 0.2712 & 0.9477 & 0.7954
& 5.9611 & 0.9748 & 0.9214 \\

w/o Temporal Attention
& 0.2247 & \best{0.9593} & 0.8072
& 6.0227 & 0.9776 & 0.9317
& 0.2433 & \best{0.9561} & \best{0.8047}
& \best{6.0069} & 0.9763 & 0.9288
& 0.2620 & \best{0.9508} & \best{0.7961}
& \best{5.9797} & 0.9753 & 0.9258 \\

Feed-forward rollout
& 0.2536 & 0.9569 & 0.7844
& 5.8919 & 0.9773 & 0.9324
& 0.2697 & 0.9546 & 0.7841
& 5.8582 & 0.9757 & 0.9291
& 0.2878 & 0.9498 & 0.7762
& 5.8200 & 0.9740 & 0.9269 \\

\midrule

\textbf{GazeAhead}
& \best{0.2230} & 0.9587 & 0.8049
& 6.0205 & \best{0.9781} & \best{0.9328}
& \best{0.2420} & 0.9551 & 0.8018
& 5.9840 & \best{0.9769} & \best{0.9302}
& \best{0.2611} & 0.9500 & 0.7925
& 5.9386 & \best{0.9759} & \best{0.9275} \\

\bottomrule
\end{tabular}
\end{table*}

\begin{table*}[t]
\centering
\caption{
Horizon-wise ablation results on DR(eye)VE. Bold indicates the best result
at each anticipation horizon.
}
\label{tab:supp_ablation_dreyeve}
\scriptsize
\setlength{\tabcolsep}{2.2pt}
\begin{tabular}{lccccccccc}
\toprule
& \multicolumn{3}{c}{\textbf{0.6 s}}
& \multicolumn{3}{c}{\textbf{1.2 s}}
& \multicolumn{3}{c}{\textbf{1.8 s}} \\
\cmidrule(lr){2-4}
\cmidrule(lr){5-7}
\cmidrule(lr){8-10}

\textbf{Variant}
& KLD $\downarrow$ & CC $\uparrow$ & SIM $\uparrow$
& KLD $\downarrow$ & CC $\uparrow$ & SIM $\uparrow$
& KLD $\downarrow$ & CC $\uparrow$ & SIM $\uparrow$ \\
\midrule

Final layer only
& 1.2484 & 0.6169 & 0.4490
& 1.3088 & 0.6005 & 0.4392
& 1.3722 & 0.5835 & 0.4267 \\

w/o Temporal Attention
& 1.2457 & \best{0.6216} & 0.4521
& 1.3207 & 0.6004 & 0.4396
& 1.3864 & 0.5825 & 0.4279 \\

Feed-forward rollout
& 1.2594 & 0.6176 & 0.4547
& 1.3190 & 0.6013 & 0.4450
& 1.3750 & 0.5856 & 0.4323 \\

\midrule

\textbf{GazeAhead}
& \best{1.2181} & 0.6212 & \best{0.4734}
& \best{1.2817} & \best{0.6032} & \best{0.4602}
& \best{1.3391} & \best{0.5870} & \best{0.4432} \\

\bottomrule
\end{tabular}
\end{table*}

\subsection{Performance Across Anticipation Horizons}
\label{sec:supp_horizon}

\begin{figure*}[t]
    \centering
    \includegraphics[width=\textwidth]{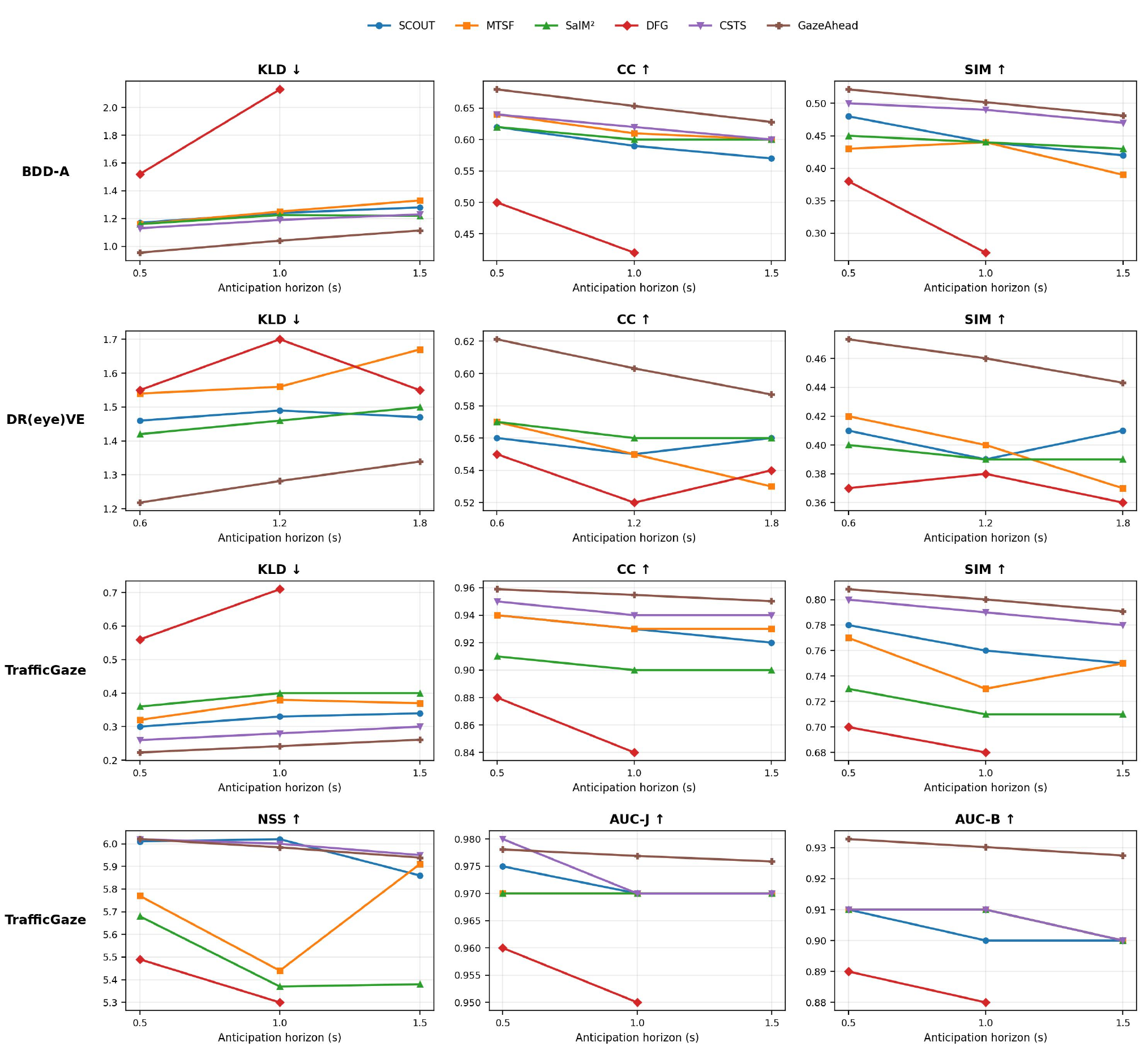}
    \caption{
    Performance across anticipation horizons on BDD-A, DR(eye)VE, and
    TrafficGaze. KLD, CC, and SIM are reported for all datasets, while NSS,
    AUC-J, and AUC-B are additionally reported for TrafficGaze. Lower KLD
    indicates better performance, while higher values are better for all
    other metrics. Curves are omitted at horizons for which a method was not
    evaluated.
    }
    \label{fig:supp_horizon_trends}
\end{figure*}

Tables 2 and 3 in the main paper report the quantitative comparison across all evaluated anticipation horizons showing that GazeAhead achieves the strongest overall distribution-level performance across BDD-A, DR(eye)VE, and TrafficGaze. Here, Figure~\ref{fig:supp_horizon_trends} complements those results by explicitly visualizing how prediction quality evolves as the anticipation horizon increases, allowing us to examine the temporal robustness of each method rather than only its performance at individual horizons.

Across datasets, GazeAhead exhibits a gradual rather than abrupt degradation as predictions extend farther into the future. On BDD-A, KLD increases from \(0.95\) at 0.5~s to \(1.09\) at 1.5~s, while CC decreases from \(0.68\) to \(0.63\). A similar pattern is observed on DR(eye)VE, where KLD increases from \(1.22\) to \(1.34\) between 0.6 and 1.8~s and CC decreases from \(0.62\) to \(0.59\). Thus, although prediction becomes more difficult with temporal distance, we do not observe a sharp deterioration at later anticipation horizons.

The relative advantage over the competing methods is also preserved throughout the evaluated range, although the margin generally narrows at longer horizons. On BDD-A, GazeAhead improves KLD over the strongest competing method by \(0.18\) at 0.5~s and by \(0.13\) at 1.5~s. On DR(eye)VE, the corresponding KLD margin decreases from \(0.20\) at 0.6~s to \(0.13\) at 1.8~s, while on TrafficGaze it changes from \(0.04\) at 0.5~s to \(0.04\) at 1.5~s. Despite this narrowing on BDD-A and DR(eye)VE, GazeAhead remains the best-performing method in KLD, CC, and SIM at the longest evaluated horizon on all three datasets. 

On TrafficGaze, while GazeAhead's KLD increases from \(0.22\) to \(0.26\), CC changes only from \(0.96\) to \(0.95\), SIM from \(0.80\) to \(0.79\), and AUC-J/AUC-B remain unchanged at the reported precision. Longer-horizon predictions therefore exhibit increased distributional error while largely retaining their spatial agreement and fixation-discrimination performance. Individual baselines show some non-monotonic fluctuations across horizons, but the overall results indicate that GazeAhead remains robust as temporal prediction distance increases.

\subsection{Extended Analysis Across JS-Divergence Quartiles}
\label{sec:supp_js}

\begin{figure*}[t]
    \centering

    \begin{minipage}[t]{0.32\textwidth}
        \centering
        \includegraphics[width=\linewidth]{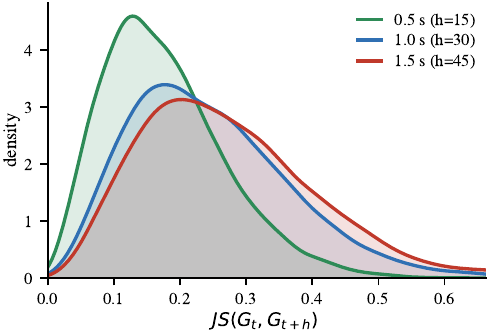}\\[-1mm]
        (a) BDD-A
    \end{minipage}
    \hfill
    \begin{minipage}[t]{0.32\textwidth}
        \centering
        \includegraphics[width=\linewidth]{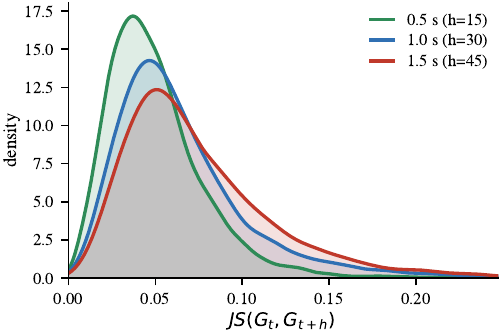}\\[-1mm]
        (b) TrafficGaze
    \end{minipage}
    \hfill
    \begin{minipage}[t]{0.32\textwidth}
        \centering
        \includegraphics[width=\linewidth]{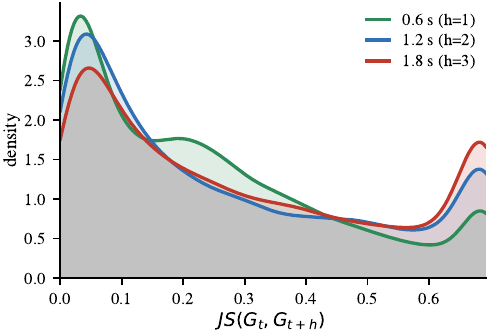}\\[-1mm]
        (c) DR(eye)VE
    \end{minipage}

    \caption{
    Distribution of current-to-future JS divergence across anticipation
    horizons on (a) BDD-A, (b) TrafficGaze, and (c) DR(eye)VE.
    }
    \label{fig:supp_js_distributions}
\end{figure*}

Our gaze-distribution shift analysis groups samples independently within each dataset and anticipation horizon into quartiles from Q1 (smallest change) to Q4 (largest change). Figure~\ref{fig:supp_js_distributions} shows the underlying JS-divergence distributions used to form these groups. The distributions vary with anticipation horizon: BDD-A progressively broadens toward larger JS values, TrafficGaze shows a smaller shift toward higher divergence, and DR(eye)VE exhibits increased density in the high-divergence region at longer horizons. Thus, Q1--Q4 represent relative levels of gaze change within each horizon rather than fixed absolute JS ranges.

\begin{figure*}[t]
    \centering
    \includegraphics[width=0.9\textwidth]{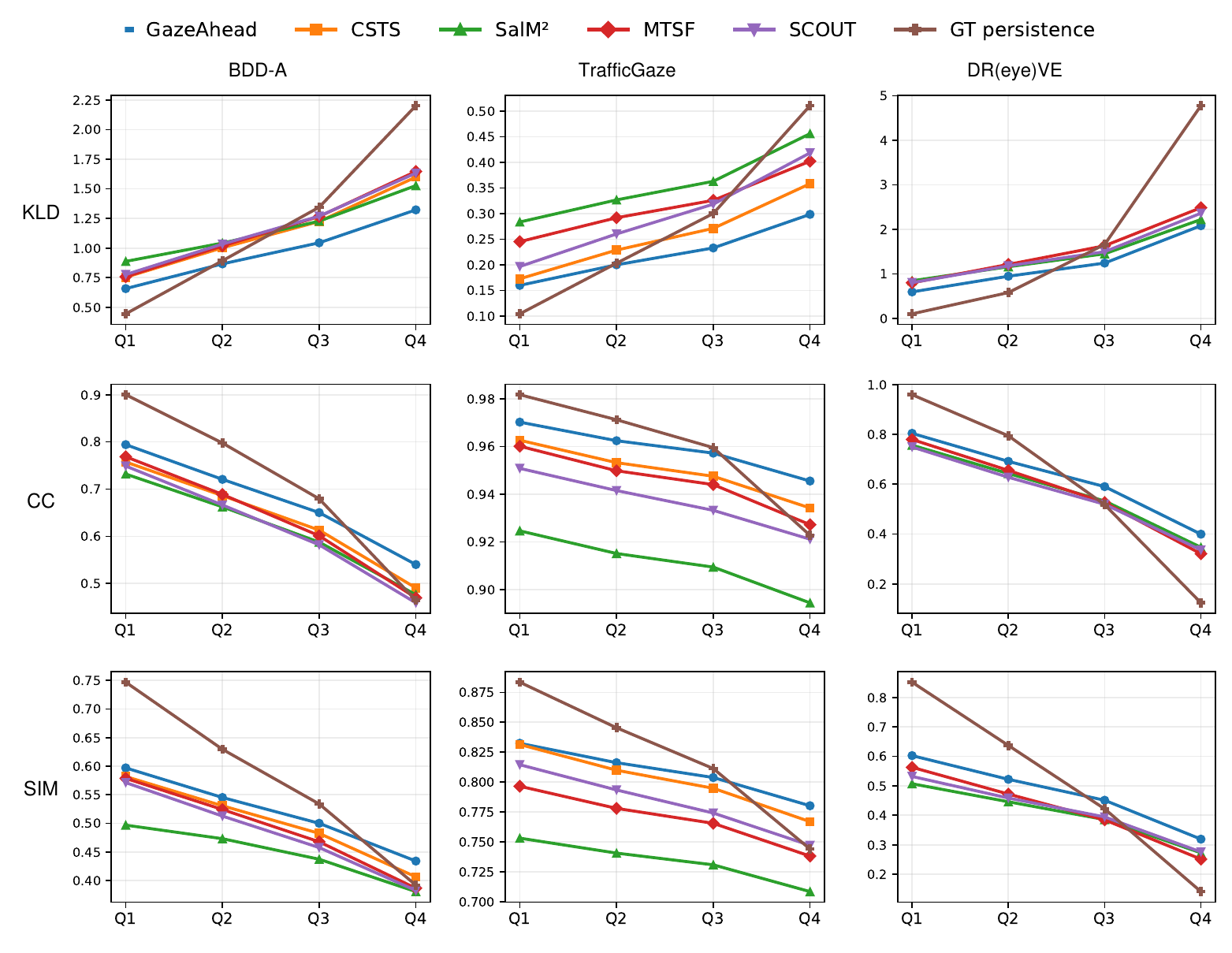}
    \caption{
    Performance across increasing current-to-future gaze-distribution change
    at the shortest anticipation horizon on BDD-A, TrafficGaze, and
    DR(eye)VE. KLD, CC, and SIM are reported for all methods. Q1--Q4 denote
    within-horizon quartiles of JS divergence, from the smallest to the
    largest current-to-future gaze-distribution change. Learned methods are
    shown together with the current-gaze persistence diagnostic.
    }
    \label{fig:supp_js_short}
\end{figure*}

\begin{figure*}[t]
    \centering
    \includegraphics[width=0.9\textwidth]{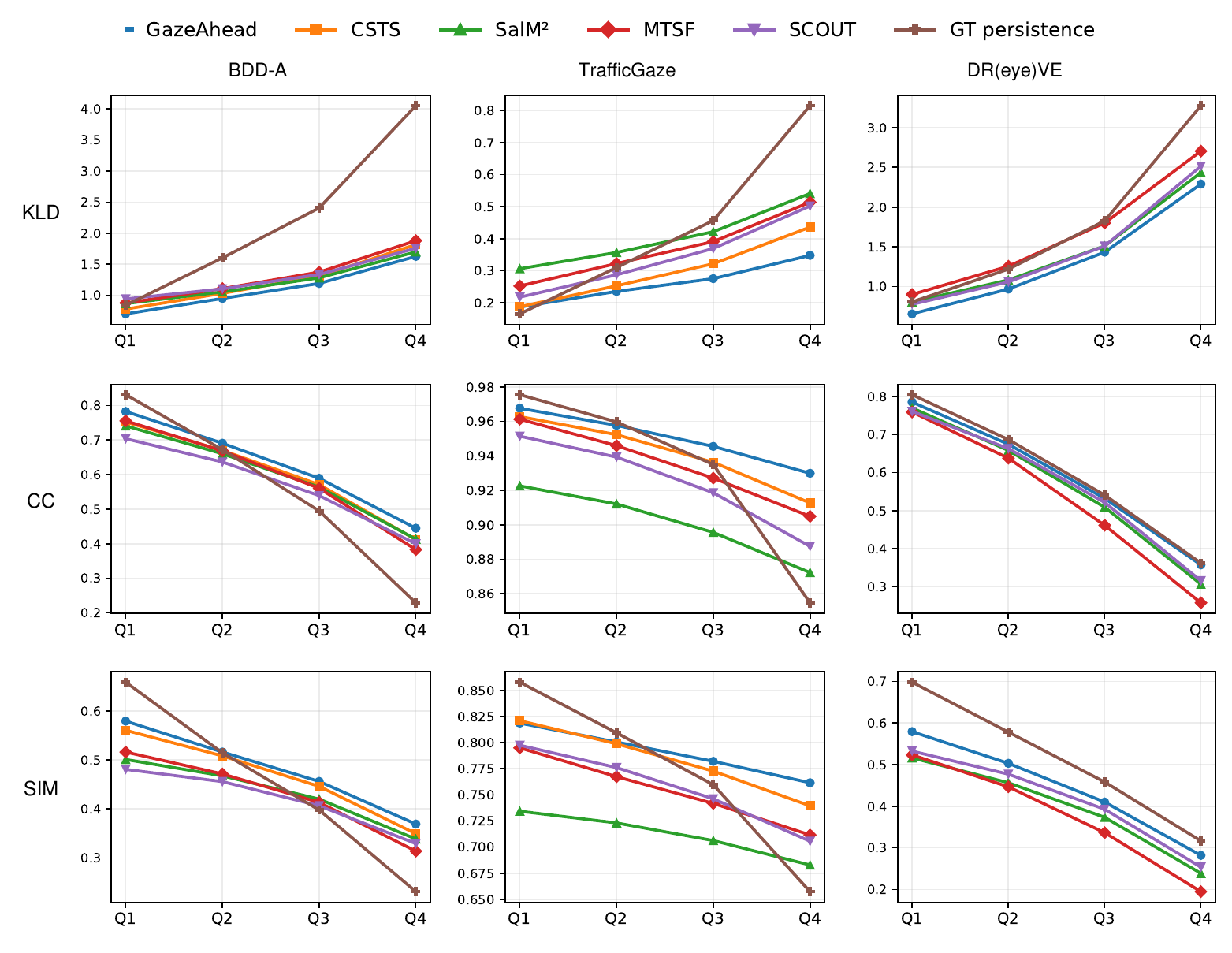}
    \caption{
    Performance across increasing current-to-future gaze-distribution change
    at the longest anticipation horizon on BDD-A, TrafficGaze, and
    DR(eye)VE. KLD, CC, and SIM are reported for all methods. Q1--Q4 denote
    within-horizon quartiles of JS divergence, from the smallest to the
    largest current-to-future gaze-distribution change. Learned methods are
    shown together with the current-gaze persistence diagnostic.
    }
    \label{fig:supp_js_long}
\end{figure*}

The main analysis focuses on the intermediate anticipation horizon. Figures~\ref{fig:supp_js_short} and~\ref{fig:supp_js_long} extend it to the shortest and longest horizons, corresponding to 0.5 and 1.5~s for BDD-A and TrafficGaze, and 0.6 and 1.8~s for DR(eye)VE. The trends observed at the intermediate horizon persist at both temporal extremes: prediction performance generally deteriorates from Q1 to Q4, while GazeAhead remains the strongest learned method in nearly all comparisons, including the high-change Q4 subsets. The persistence diagnostic provides additional insight into the effect of horizon. At the shortest horizon, it remains competitive across a larger portion of the low- and moderate-change regime, reflecting strong short-term gaze continuity. At the longest horizon, its advantage is largely confined to the lowest-change cases on BDD-A and TrafficGaze and decreases sharply toward Q4. DR(eye)VE remains more metric-dependent, with persistence retaining competitive CC and SIM at the longest horizon despite substantially worse KLD. Overall, the results confirm that GazeAhead's advantage is maintained across anticipation horizons and is not restricted to cases where future gaze remains close to its current distribution.

\begin{figure*}[t]
    \centering
    \setlength{\tabcolsep}{1pt}
    \begin{tabular}{@{}ccccccc@{}}

    \textbf{Current GT} &
    \textbf{Future GT} &
    \textbf{GazeAhead (ours)} &
    \textbf{CSTS} &
    \textbf{SCOUT} &
    \textbf{MTSF} &
    \textbf{SalM$^2$}  \\[2pt]

    \includegraphics[width=0.138\textwidth]{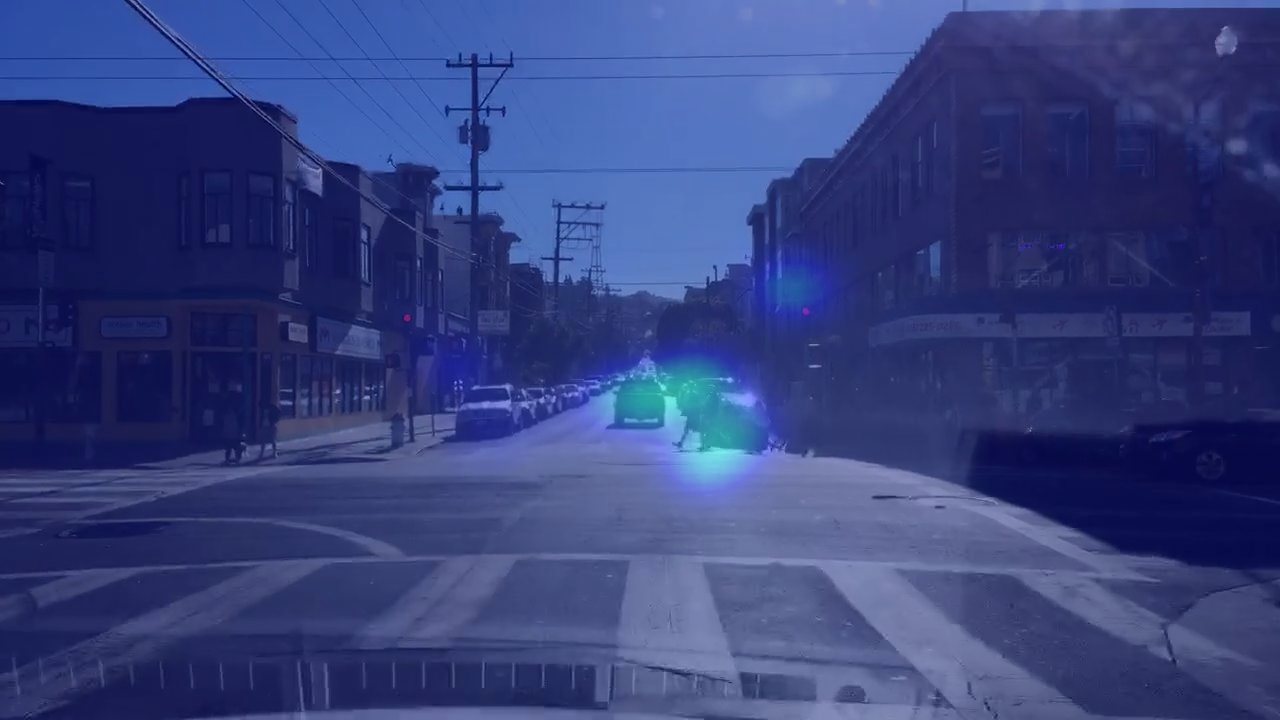} &
    \includegraphics[width=0.138\textwidth]{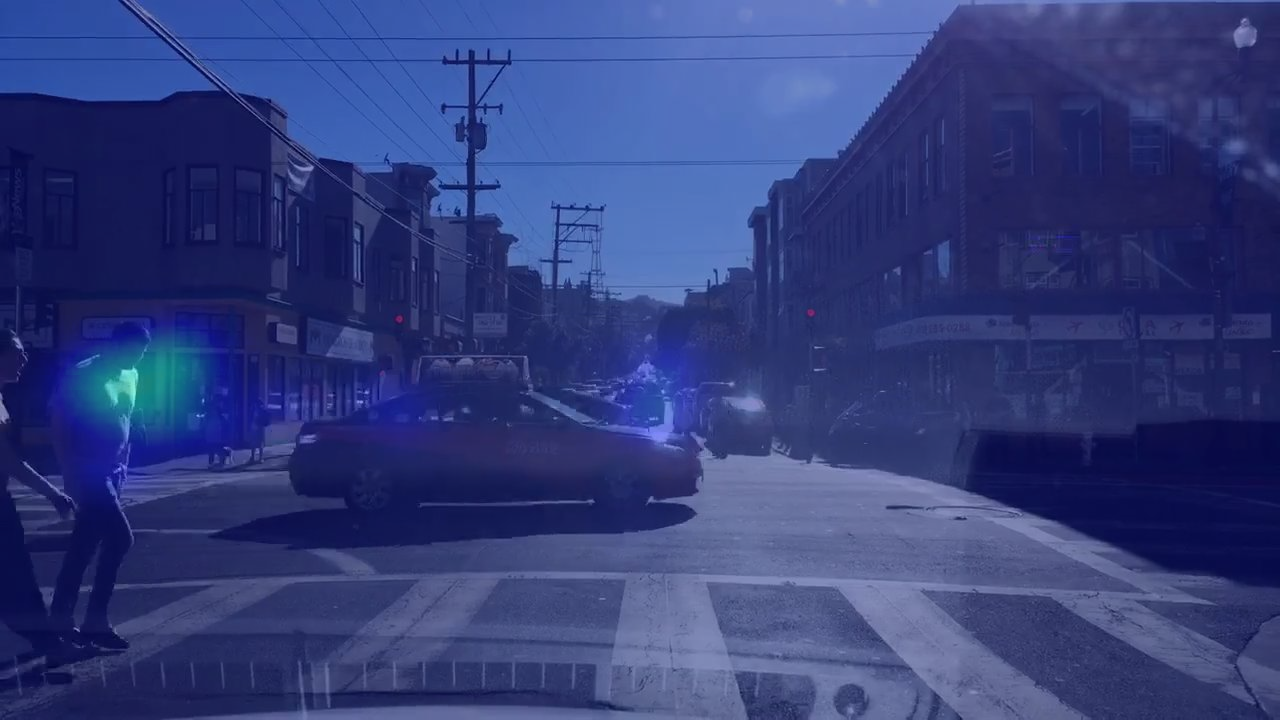} &
    \includegraphics[width=0.138\textwidth]{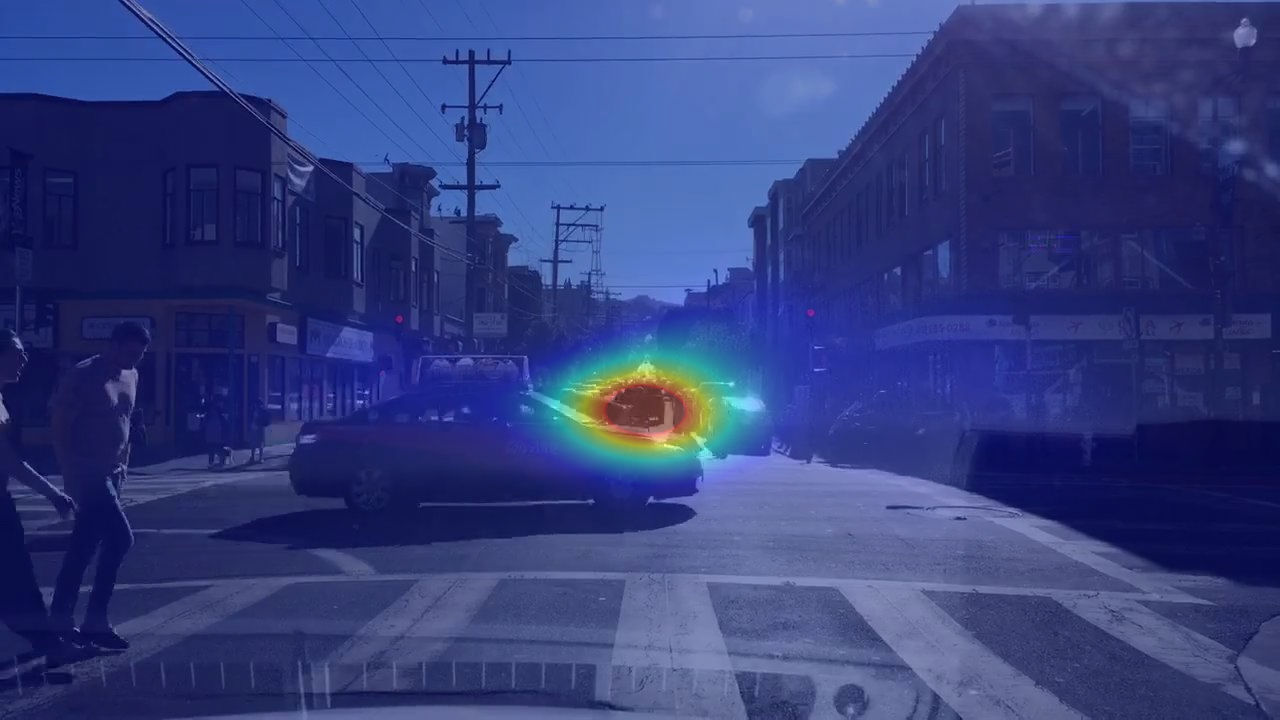} &
    \includegraphics[width=0.138\textwidth]{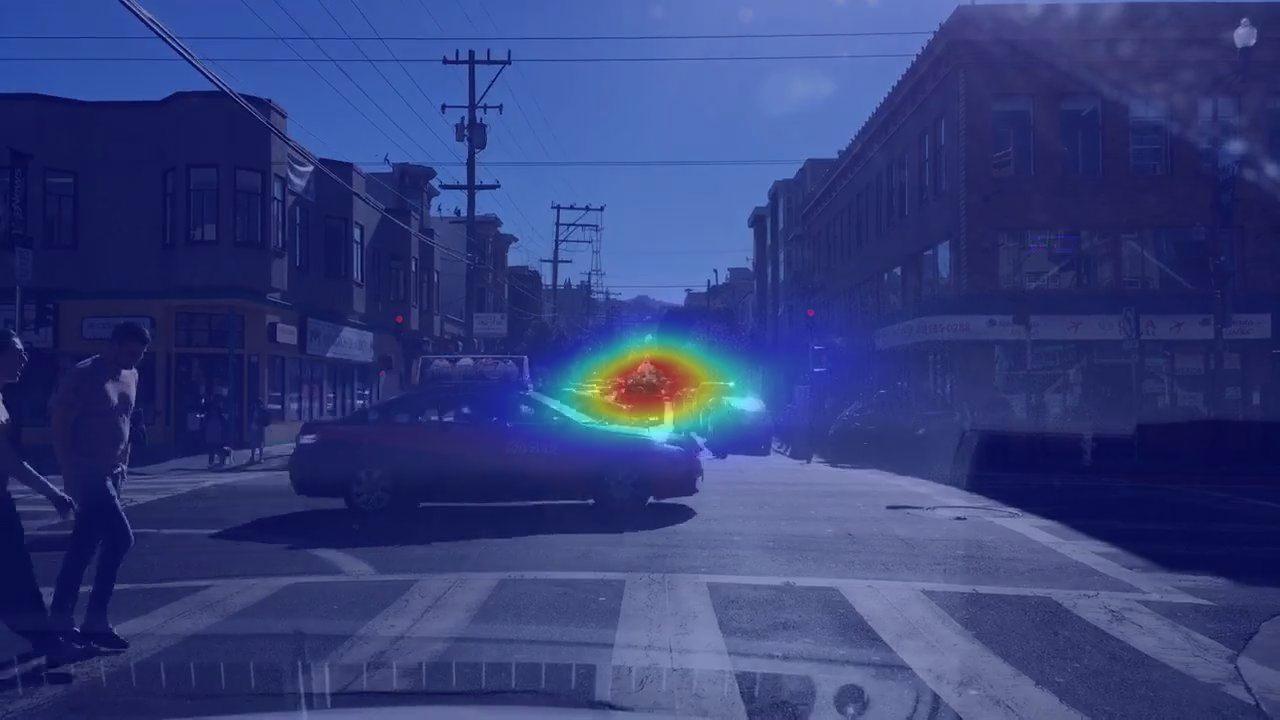} &
    \includegraphics[width=0.138\textwidth]{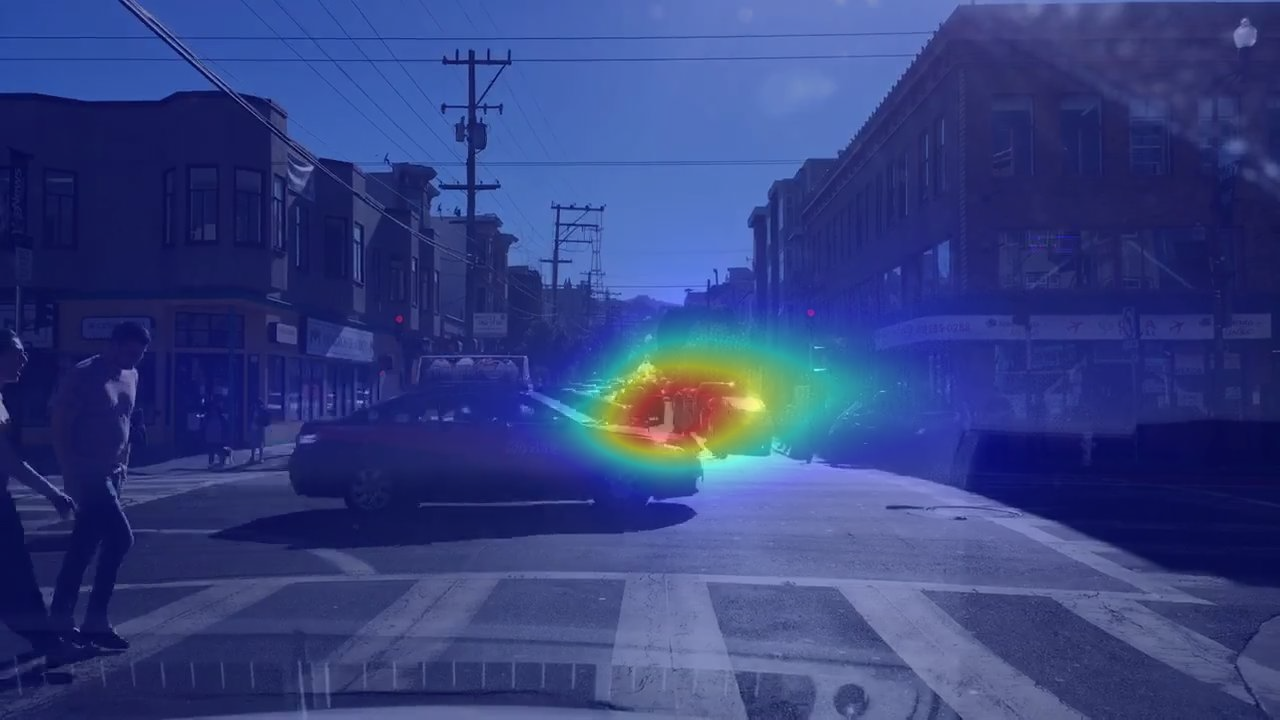} &
    \includegraphics[width=0.138\textwidth]{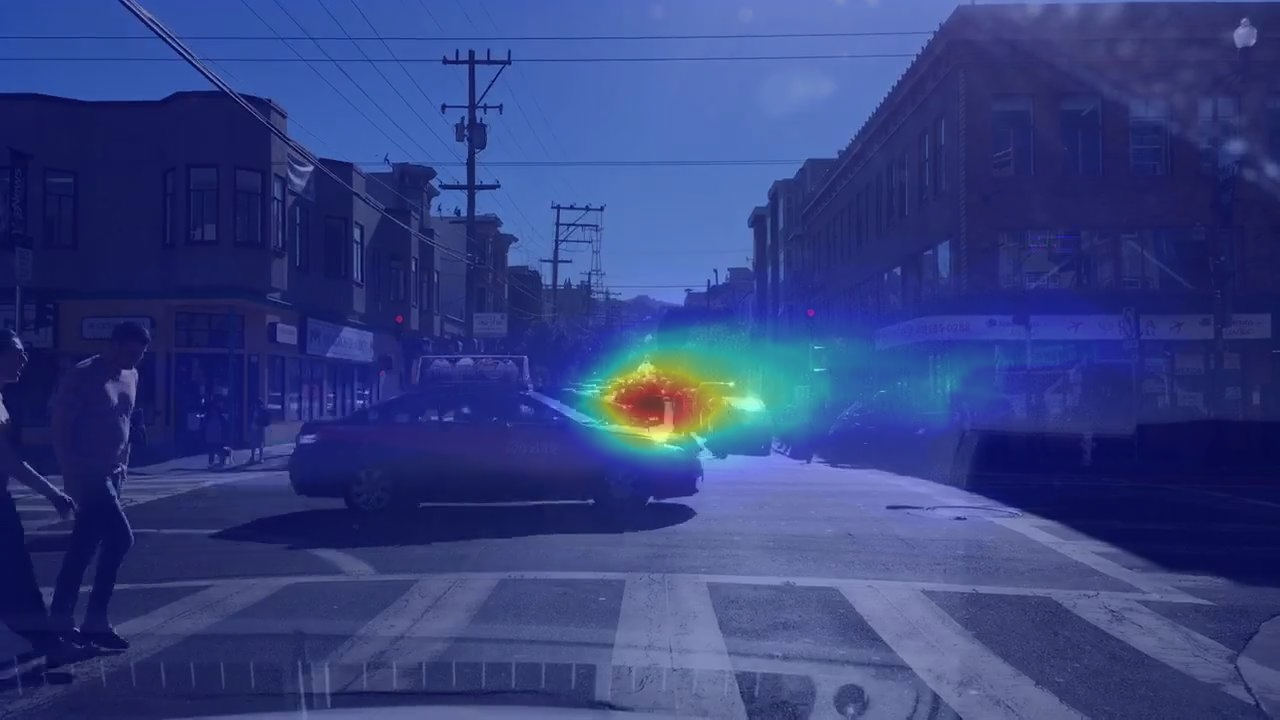} &
    \includegraphics[width=0.138\textwidth]{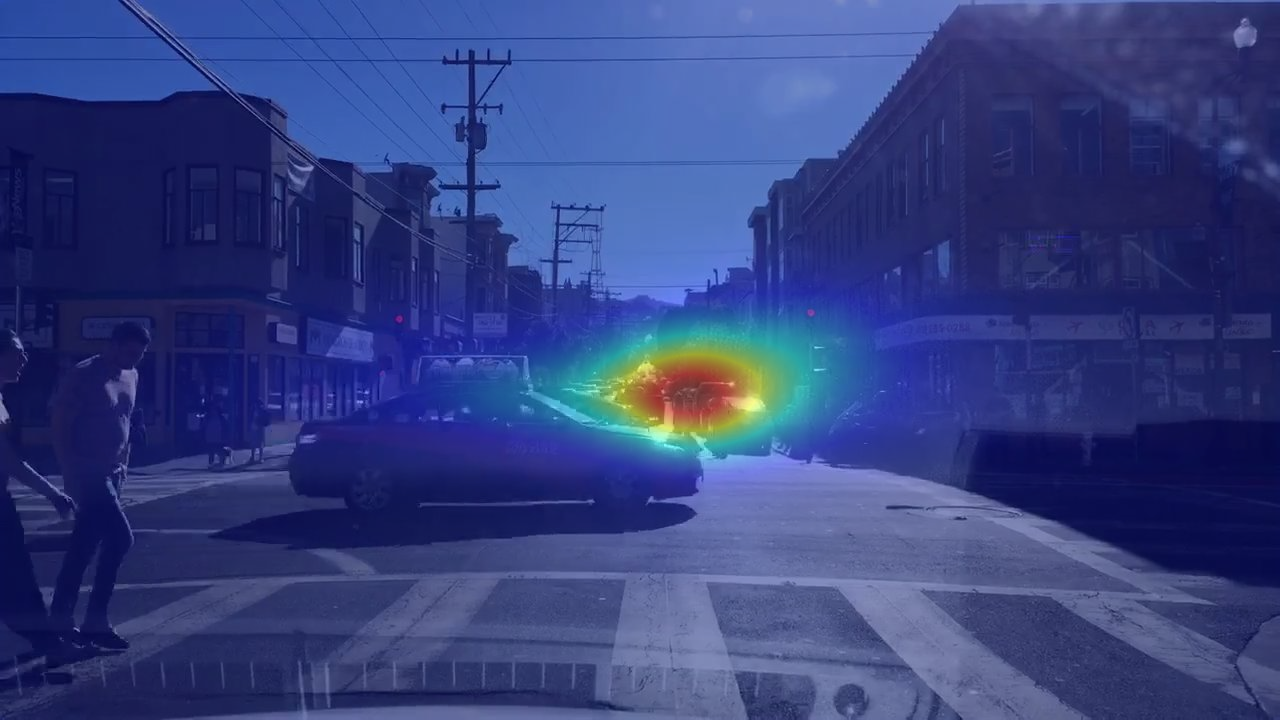}
    \\[2pt]
    
    \includegraphics[width=0.138\textwidth]{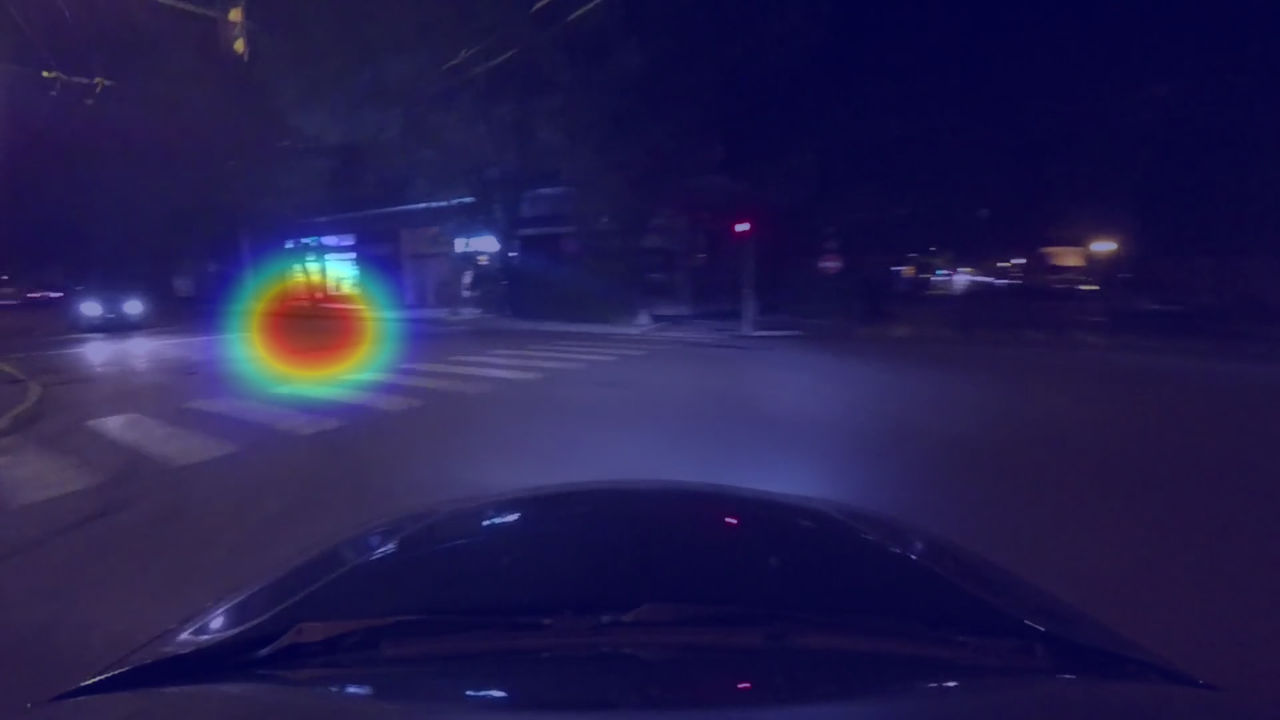} &
    \includegraphics[width=0.138\textwidth]{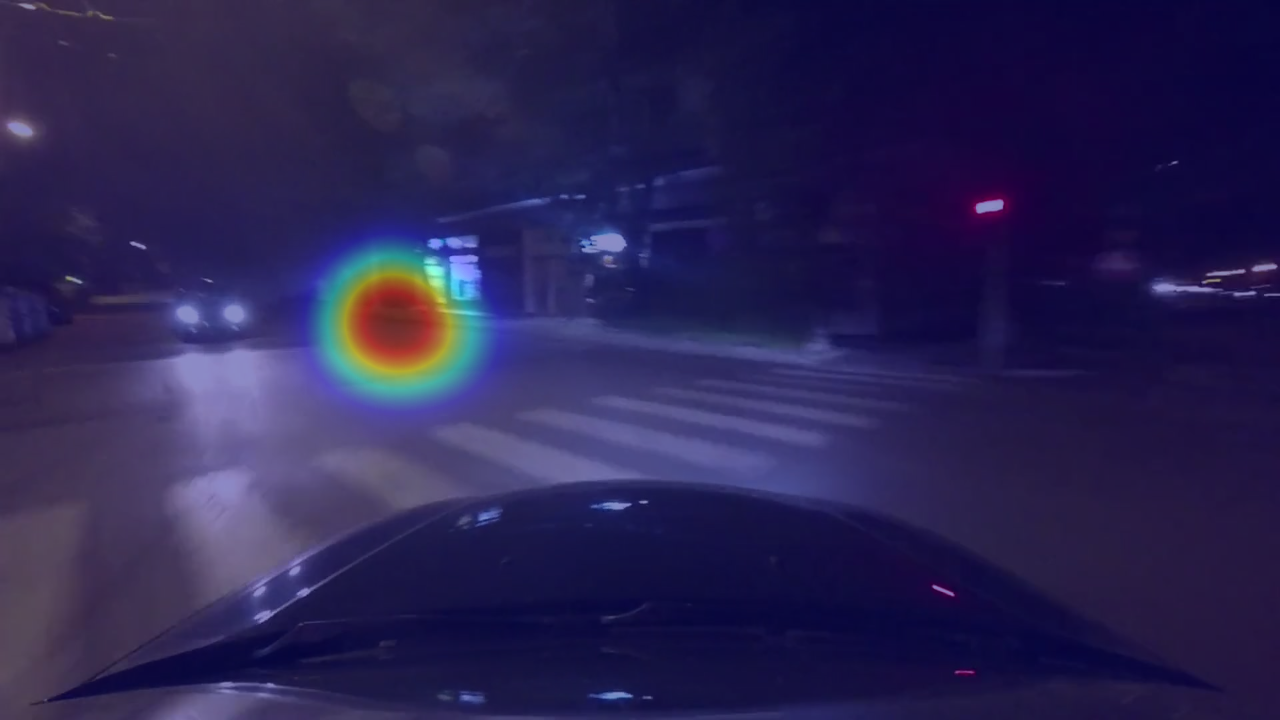} &
    \includegraphics[width=0.138\textwidth]{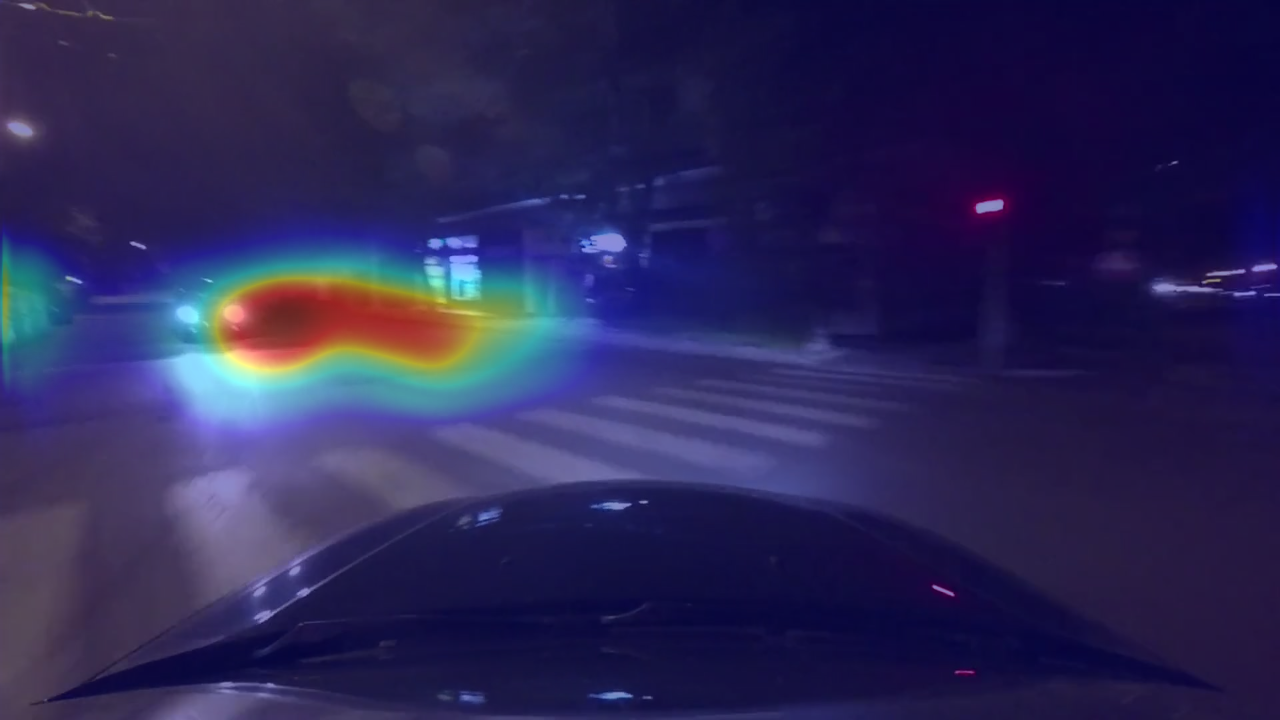} &
    \begin{minipage}[c]{0.138\textwidth}
        \centering
        \textit{n/a}
    \end{minipage} &
    \includegraphics[width=0.138\textwidth]{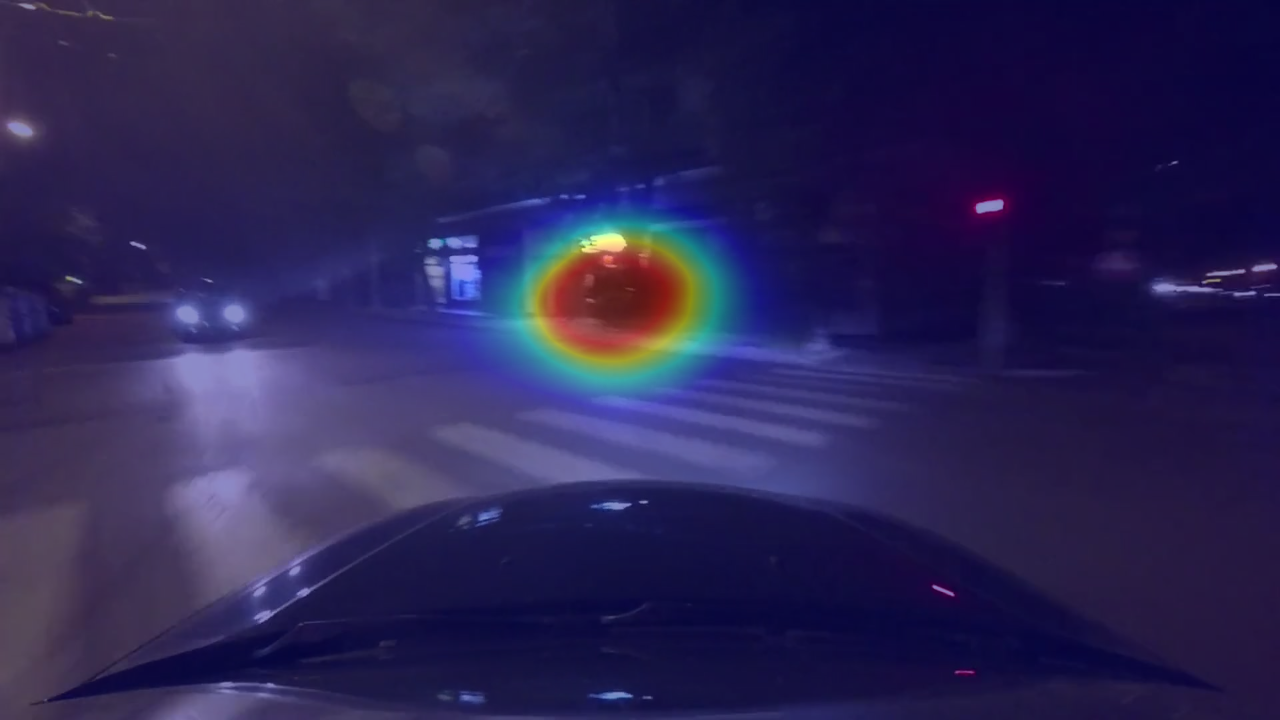} &
    \includegraphics[width=0.138\textwidth]{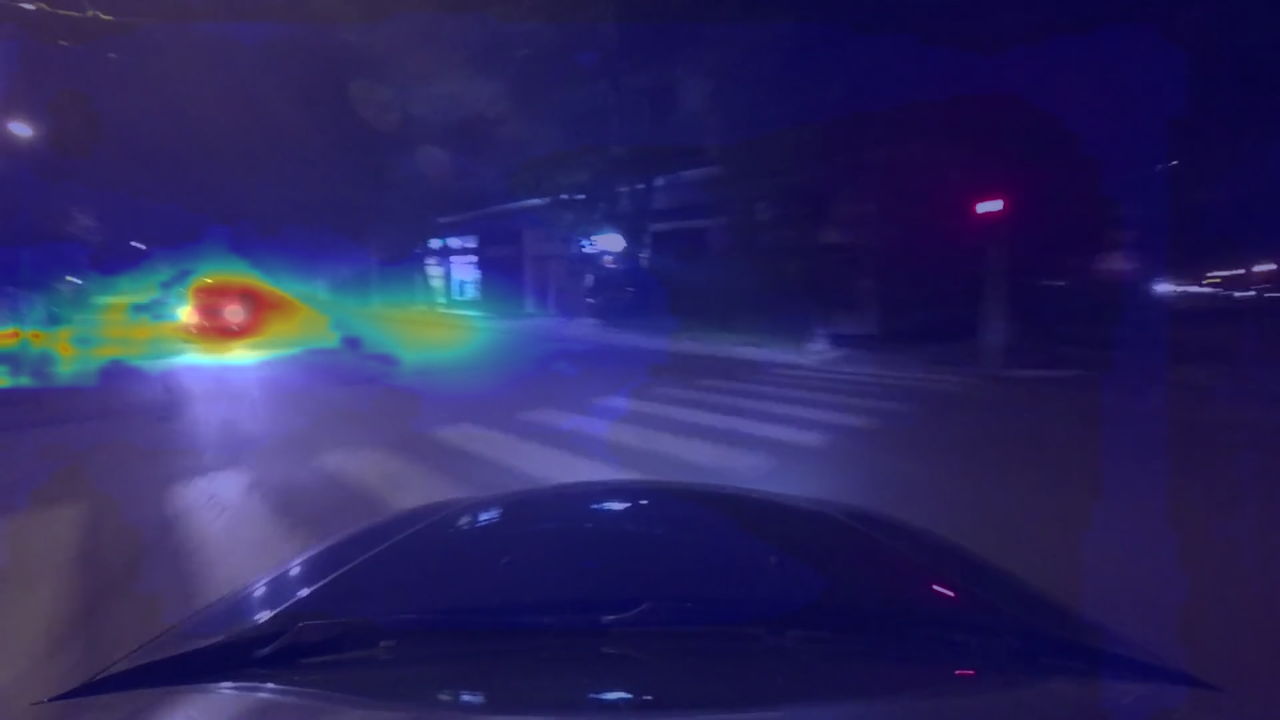} &
    \includegraphics[width=0.138\textwidth]{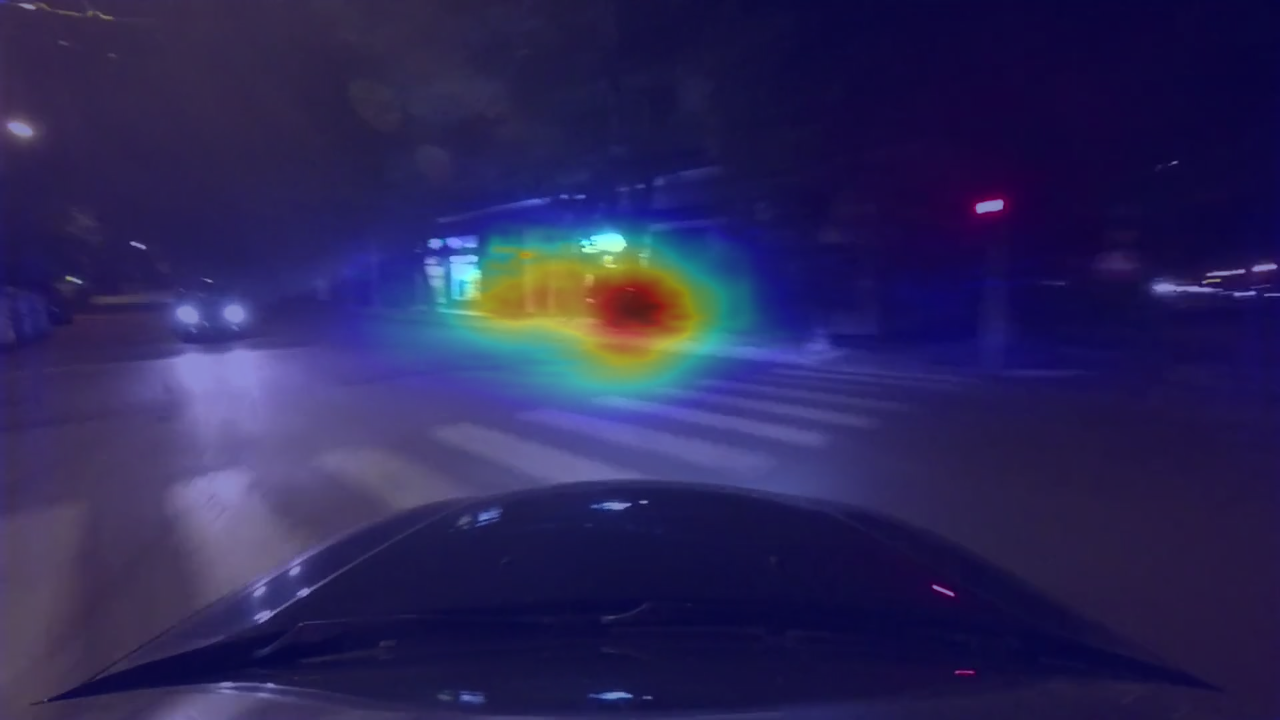}
    \\[2pt]

    \includegraphics[width=0.138\textwidth]{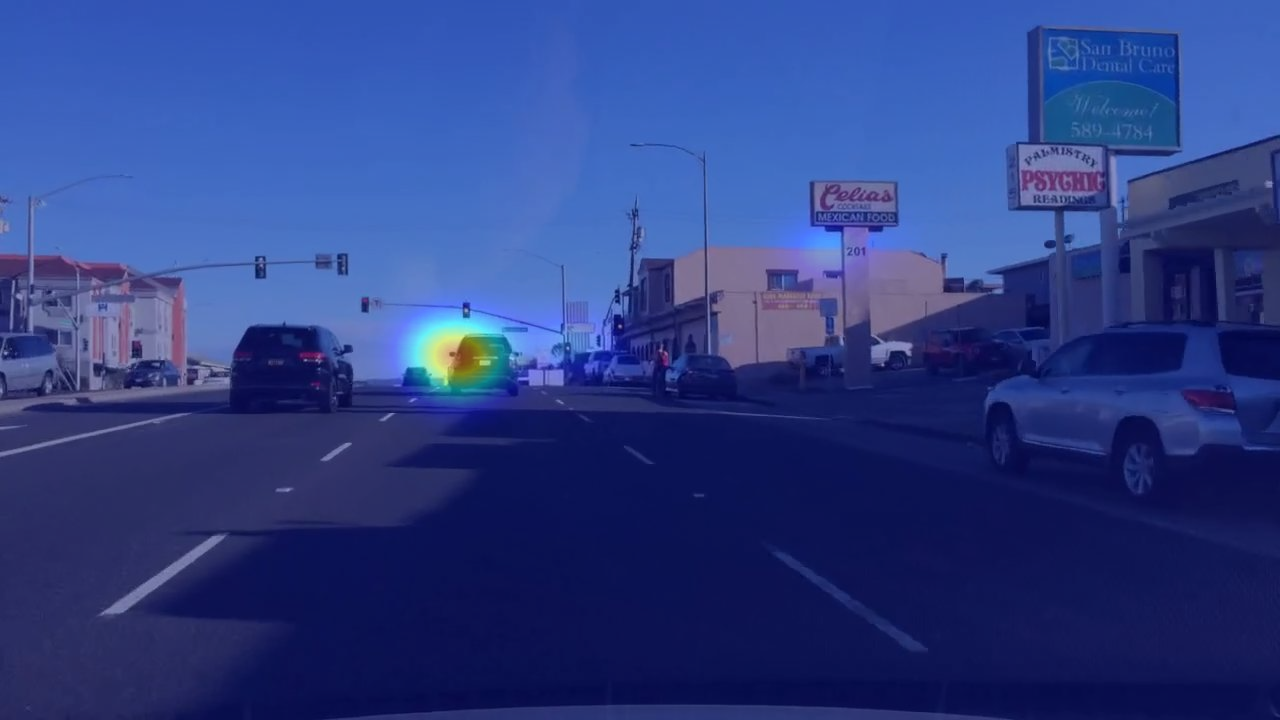} &
    \includegraphics[width=0.138\textwidth]{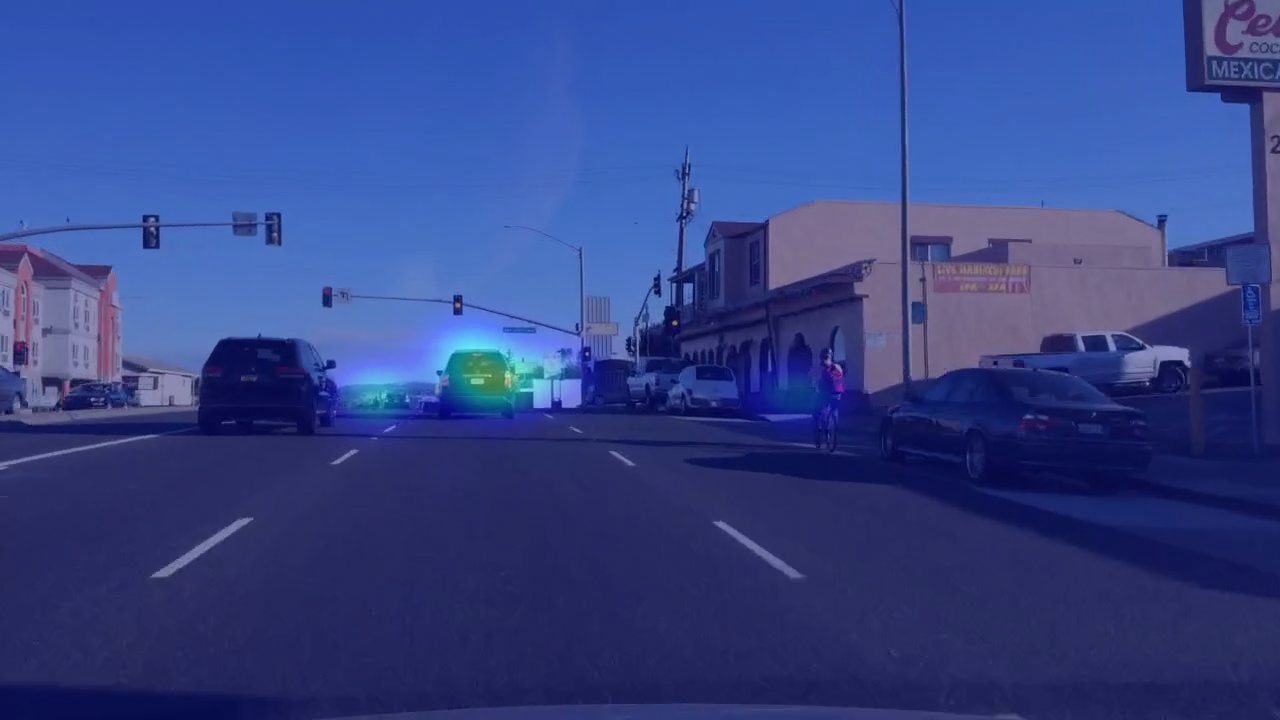} &
    \includegraphics[width=0.138\textwidth]{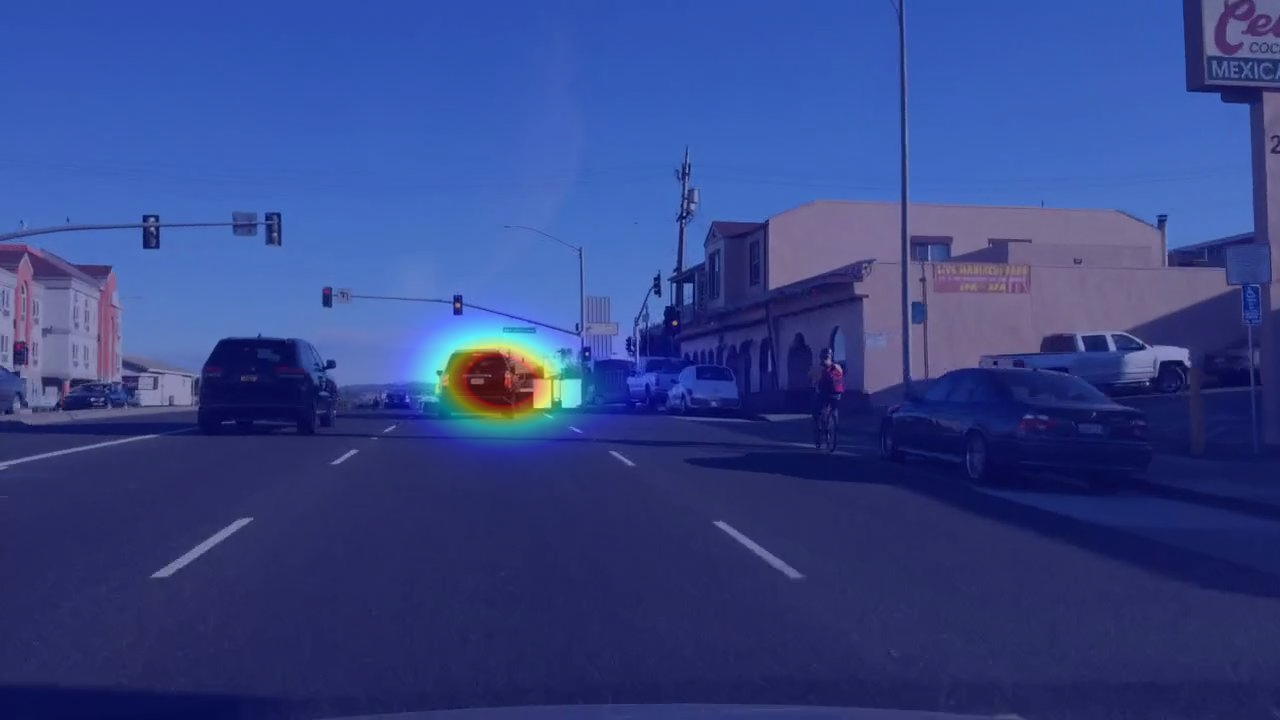} &
    \includegraphics[width=0.138\textwidth]{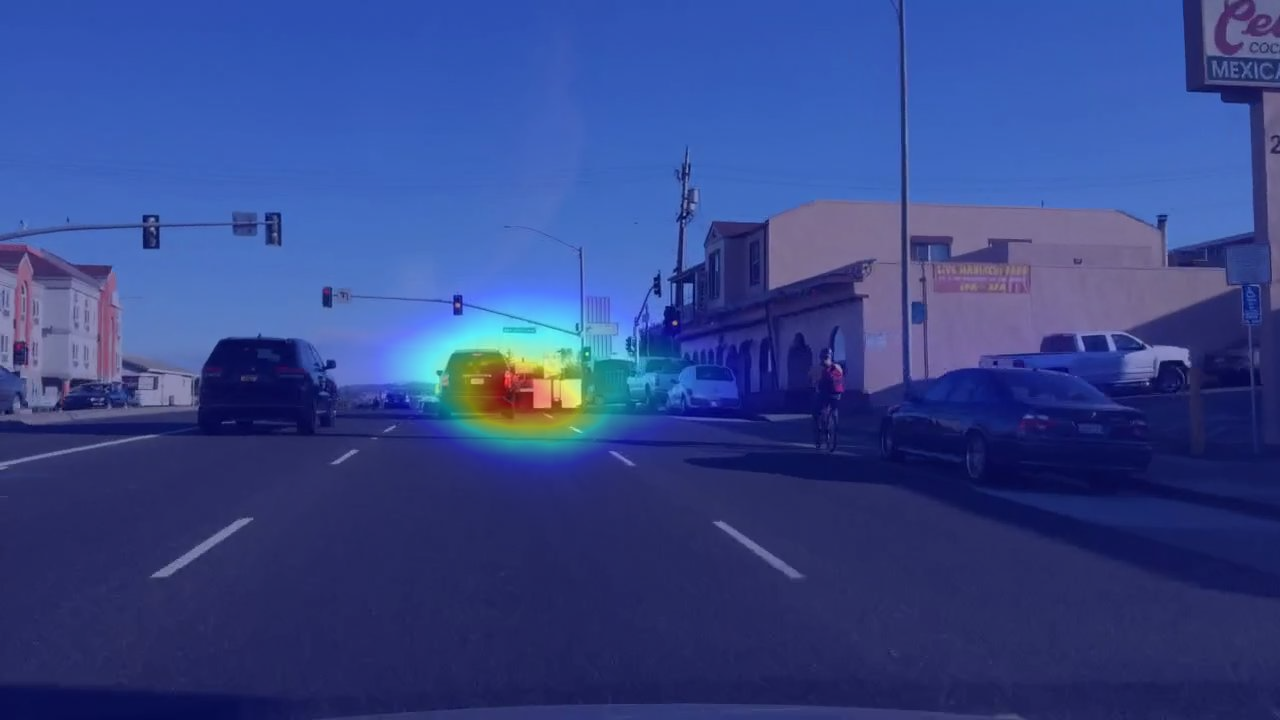} &
    \includegraphics[width=0.138\textwidth]{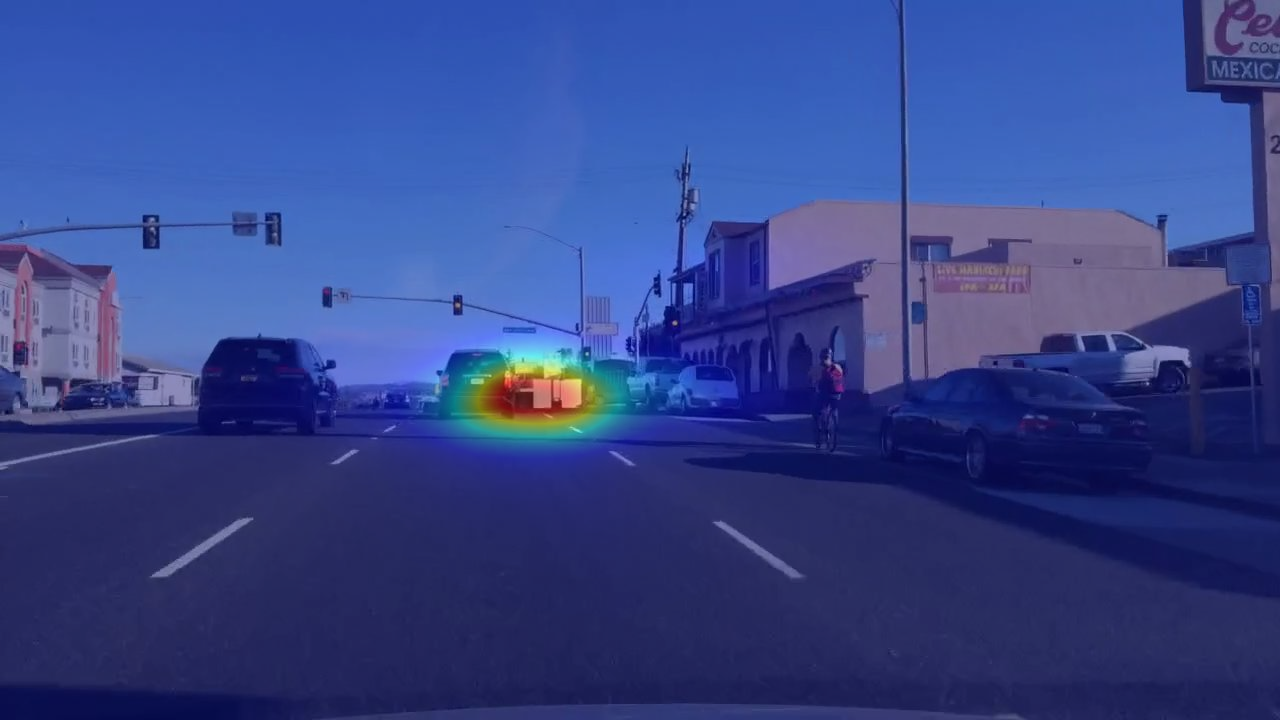} &
    \includegraphics[width=0.138\textwidth]{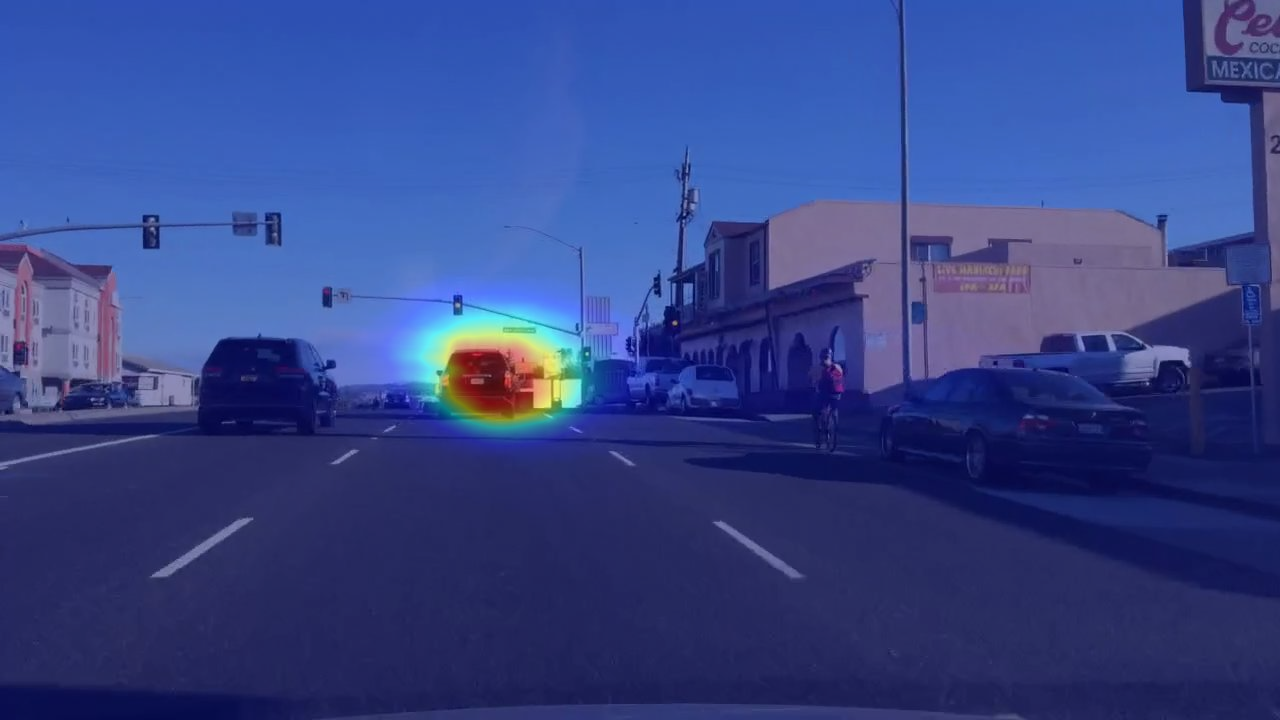} &
    \includegraphics[width=0.138\textwidth]{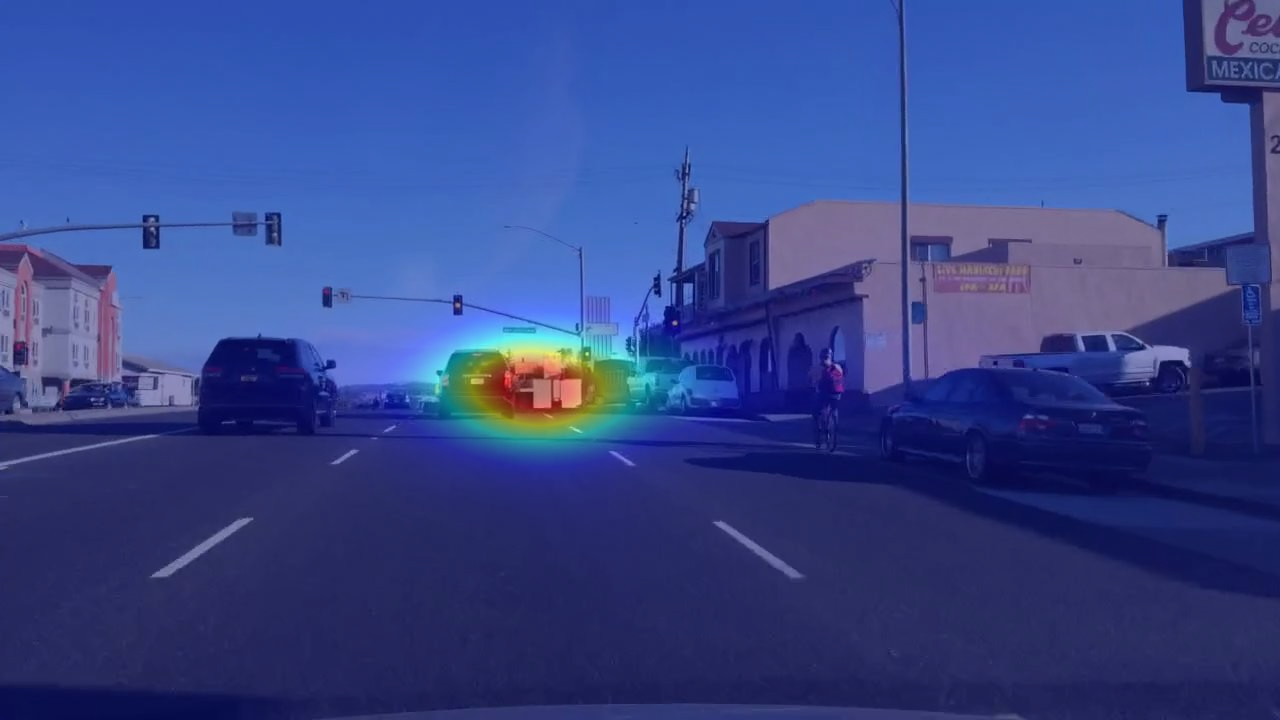}
    \\
    
    \end{tabular}

    \caption{Qualitative comparison of representative failure cases for future driver gaze anticipation from BDD-A (first and third rows) and DR(eye)VE (second row), including newly emerging scene content, strong ego-motion, and a small peripheral road user. The first two columns show the ground-truth (GT) gaze distributions at the final observed frame $(t)$ and the future target $(t+\Delta)$, followed by predictions from the tested methods. The future RGB frame is shown only for visualization and is not available to the models at inference time. \textit{n/a} indicates that CSTS was not evaluated on DR(eye)VE.}
    \label{fig:supp_qualitative}
\end{figure*}

Figure 2 in the main paper presents representative cases in which GazeAhead successfully anticipates changes in future attention. Here, Fig.~\ref{fig:supp_qualitative} provides complementary failure cases. In the first example, the future gaze shifts toward a vehicle that becomes visible only after the observation window. GazeAhead and all competing methods fail to predict this newly attended region, reflecting a fundamental limitation of egocentric visual anticipation when the future gaze target is not yet observable.

In the second example, a left turn induces substantial ego-motion and a large change in viewpoint between the observed and future frames. GazeAhead shifts its prediction toward the left side of the scene but does not localize the future gaze accurately, while the competing methods also fail to reproduce the future attended region. This illustrates the difficulty of anticipating gaze under strong viewpoint changes from egocentric video alone. In the third example, a small peripheral road user on the right becomes substantially more salient in the future scene, while GazeAhead remains concentrated closer to the central roadway, revealing a limitation in anticipating the future relevance of small peripheral actors before they become visually dominant.

Overall, these representative failure cases reveal limitations of the current model in scenarios involving newly emerging scene content, strong viewpoint changes, and small peripheral actors whose future relevance is only weakly indicated in the observed video.

\section{Discussion}
\label{sec:discussion}

Our results show that observed egocentric driving video contains predictive information about how driver attention will evolve beyond the current frame. This is particularly relevant when future gaze differs greatly from current gaze, where simply persisting the current attention distribution becomes less informative. The JS-divergence analysis shows that GazeAhead remains effective in these higher-change subsets, suggesting that the model can exploit information in the observed scene beyond short-term gaze continuity. Importantly, this finding concerns the prediction of future gaze distributions. Although anticipating driver attention may be useful for applications such as risk anticipation or attention-aware scene understanding, we do not evaluate downstream driving performance and therefore do not claim that improved gaze anticipation directly translates into improved safety or autonomous-driving decisions.

The ablation results provide further insight into the source of these gains. Multi-depth Drive-JEPA representations provide the most consistent improvements in KLD and CC, suggesting that information distributed across different representation depths is useful for future gaze prediction. Temporal self-attention contributes most clearly on DR(eye)VE, while recurrent rollout yields stronger benefits on TrafficGaze and DR(eye)VE and is more comparable to feed-forward forecasting on BDD-A. These dataset-dependent effects suggest that the value of temporal modeling may depend on properties such as observation duration and scene dynamics, although our experiments do not isolate these factors causally. 

The baseline comparisons show that CSTS is one of the strongest competing methods on BDD-A and TrafficGaze despite being originally developed for gaze anticipation in everyday egocentric activities rather than driving. In particular, it is generally stronger than the driving-specific SCOUT, MTSF, and SalM$^2$ baselines, which were originally designed for current-gaze prediction and are adapted here to future gaze prediction. This pattern suggests that a formulation explicitly designed for future gaze anticipation may be advantageous even when transferred from a different application domain. However, Deep Future Gaze is also designed for egocentric gaze anticipation and performs less strongly in our experiments; its results cannot isolate the effects of its single-frame input, explicit future-frame generation, and prediction architecture.

Several limitations still remain. Prediction performance gradually declines as the anticipation horizon increases, indicating that longer-horizon gaze anticipation remains more challenging. Performance can also degrade when relevant scene content is not yet visible, when strong ego-motion changes the viewpoint, when small peripheral actors become important only later, or when future gaze depends on latent driver intentions that cannot be reliably inferred from visual observations. Differences in temporal sampling, observation duration, and collection protocols across BDD-A, TrafficGaze, and DR(eye)VE also limit direct conclusions from cross-dataset performance differences. Future work should therefore improve robustness at longer anticipation horizons, study cross-dataset and cross-domain generalization, and evaluate whether anticipated gaze provides measurable benefits when integrated into downstream driving tasks.






\end{document}